\pdfoutput=1
\documentclass{article}
\usepackage{microtype,graphicx,booktabs}
\usepackage[hyperfootnotes=false]{hyperref}
\usepackage{array}
\usepackage[preprint]{icml2027}
\hypersetup{pdfsubject={Image quality assessment by self-calibration}}
\usepackage{amsmath,amssymb,amsthm,placeins,colortbl}
\usepackage{tikz,pgfplots}
\usetikzlibrary{arrows.meta,calc}
\pgfplotsset{compat=1.17}
\definecolor{oldscore}{HTML}{295D97}
\definecolor{newscore}{HTML}{C24E2D}
\definecolor{visdiff}{HTML}{08766F}
\definecolor{coldgray}{HTML}{647482}
\definecolor{blueaxis}{HTML}{255C99}
\definecolor{pine}{HTML}{087569}
\definecolor{rust}{HTML}{B54B19}
\definecolor{ink}{HTML}{293846}
\definecolor{mist}{HTML}{E6F3F0}
\pgfplotsset{chart/.style={axis lines=left,axis line style={black!85,thin,-},
  tick style={ink},tick align=outside,ticklabel style={font=\footnotesize},
  label style={font=\small},grid style={black!13},legend style={font=\footnotesize,draw=none,fill=none},
  every axis plot/.append style={line width=1.15pt},clip=false}}
\definecolor{gapred}{HTML}{CE4022}
\definecolor{gapgold}{HTML}{B57919}
\definecolor{gapteal}{HTML}{00877B}
\definecolor{gapblue}{HTML}{164F99}
\tikzset{gapone/.style={gapred,line width=1.55pt,mark=*,mark size=2.05pt,
    mark options={solid,fill=gapred,line width=.65pt}},
 gaptwo/.style={gapgold,line width=1.05pt,dash pattern=on 4pt off 2pt,
    mark=square*,mark size=1.7pt,mark options={solid,fill=white,line width=1pt}},
 gapthree/.style={gapteal,line width=1.05pt,dash pattern=on 1.8pt off 1.45pt,
    mark=triangle*,mark size=2.1pt,mark options={solid,fill=white,line width=1pt}},
 gapfour/.style={gapblue,line width=1.55pt,mark=diamond*,mark size=2.55pt,
    mark options={solid,fill=gapblue,line width=.65pt}}}
\newcommand{\SCtwo}{\texorpdfstring{\textup{SC\textsuperscript{2}}}{SC2}}
\newcommand{\QDASC}{\mbox{QDA-\SCtwo}}
\newcommand{\SCtwoFull}{\textbf{s}elf-\textbf{c}alibration by \textbf{c}omparison~(\SCtwo)}
\newcommand{\tvec}{\mathbf t}
\newcommand{\vvec}{\mathbf v}
\newcommand{\fvec}{\mathbf f}
\newcommand{\rvec}{\mathbf r}
\newcommand{\mvec}{\mathbf m}
\newcommand{\dvec}{\mathbf d}
\newcommand{\proj}{\mathbf P}
\newcommand{\Id}{\mathbf I}
\newcommand{\covmat}{\boldsymbol\Sigma}
\newcommand{\scenecov}{\widehat{\covmat}_{\mathrm{scene}}}
\newtheorem{proposition}{Proposition}[section]
\DeclareMathOperator*{\argmax}{arg\,max}
\DeclareMathOperator*{\argmin}{arg\,min}
\makeatletter
\let\tableinput\@@input
\makeatother
\usepackage{multirow}
\definecolor{tablegray}{gray}{0.93}
\newcommand{\tableformat}{%
  \renewcommand{\arraystretch}{1.05}%
  \setlength{\tabcolsep}{2pt}%
  \setlength{\lightrulewidth}{0.42pt}%
}
\newcommand{\iqsplit}[1]{\toprule
\multirow{2}{*}{#1} & \multicolumn{2}{c}{Synthetic distortions} &
\multicolumn{3}{c}{Authentic distortions} & \multirow{2}{*}{Mean}\\
\cmidrule(lr){2-3}\cmidrule(lr){4-6}
 & CSIQ & KADID & LIVE-C & KonIQ & SPAQ & \\\midrule}
\newcommand{\pairscore}[2]{%
  \makebox[2.62em][r]{$#1$}\kern.15em{\color{black!54}/}\kern.15em\makebox[2.62em][l]{$#2$}}
\newcommand{\groupheading}[2]{\multicolumn{#1}{@{}l}{\itshape #2}\\}
\newcommand{\subrule}{\midrule[.3pt]}
\newcommand{\signedpair}[2]{\makebox[2.62em][r]{$#1$}\kern.15em{\color{black!54}/}\kern.15em$#2$}
\newcommand{\gainsign}[1]{{\scriptstyle #1}}
\newcommand{\abspair}[2]{$\phantom{\gainsign{+}}#1$\kern.08em{\color{black!54}/}\kern.08em$\phantom{\gainsign{+}}#2$}
\newcommand{\gainpair}[2]{$\gainsign#1$\kern.08em{\color{black!54}/}\kern.08em$\gainsign#2$}

\newcommand{\timing}[1]{\csname speed:#1\endcsname}
\expandafter\def\csname speed:ours_RN50\endcsname{$48.27$}
\expandafter\def\csname speed:ours_ViT-L-14\endcsname{$38.55$}
\expandafter\def\csname speed:qda_RN50\endcsname{$76.58$}
\expandafter\def\csname speed:qda_ViT-L-14\endcsname{$49.77$}
\expandafter\def\csname speed:clipiqa\endcsname{$69.39$}
\expandafter\def\csname speed:zeniqa_port\endcsname{$169.74$}
\expandafter\def\csname speed:qualiclip\endcsname{$139.11$}
\expandafter\def\csname speed:dipiq_port\endcsname{$372.86$}
\expandafter\def\csname speed:rankiqa\endcsname{$42.76$}
\expandafter\def\csname speed:recycled\endcsname{$469.14$}
\expandafter\def\csname speed:dubma\endcsname{$355.89$}
\expandafter\def\csname speed:maclip\endcsname{$74.73$}
\expandafter\def\csname speed:hifc\endcsname{$65.80$}
\expandafter\def\csname speed:niqe\endcsname{$6.69$}
\expandafter\def\csname speed:ilniqe\endcsname{$0.08$}
\expandafter\def\csname speed:mdfs\endcsname{$1.59$}
\expandafter\def\csname speed:qdebias\endcsname{$0.40$}
\expandafter\def\csname speed:memRN50\endcsname{$118$}
\expandafter\def\csname speed:memViT-L-14\endcsname{$634$}
\expandafter\def\csname speed:pending\endcsname{}

\icmltitlerunning{Can Frozen Vision-Language Models Improve Their Own Image Quality Rankings?}
\icmlsetsymbol{corresponding}{*}
\newcommand{\email}[1]{\href{mailto:#1}{\texttt{#1}}}
\makeatletter
\renewcommand{\printAffiliationsAndNotice}[1]{%
  \global\icml@noticeprintedtrue
  \begingroup
  \let\thefootnote\relax
  \long\def\@makefntext##1{\noindent##1}%
  \footnotetext{\raggedright
    \textsuperscript{1}City University of Macau, Macau, China\\
    \textsuperscript{2}City University of Hong Kong, Hong Kong, China\\[2pt]
    Xiangjie Sui: \email{xjsui@cityu.edu.mo}\\
    Jiansheng Ruan: \email{D26091101040@cityu.edu.mo}\\
    Baoliang Chen: \email{blchen6-c@my.cityu.edu.hk}\\
    \textsuperscript{*}Corresponding author.}%
  \endgroup}
\makeatother
\begin{document}
\twocolumn[
\icmltitle{Can Frozen Vision-Language Models Improve~Their~Own~Image~Quality~Rankings?}
\begin{icmlauthorlist}
\icmlauthor{Xiangjie Sui}{macau}
\icmlauthor{Jiansheng Ruan}{macau}
\icmlauthor{Baoliang Chen}{hongkong,corresponding}
\end{icmlauthorlist}
\icmlkeywords{image quality assessment, ranking, vision-language models, calibration}
\vskip 0.3in
]
\printAffiliationsAndNotice{}
\begin{abstract}
A frozen vision--language model can assess image quality by comparing photographs with descriptions of good and poor quality, yet its scores may overlook quality differences that its visual features capture. Can the model recover this information from its own imperfect predictions? Our insight is to hold scene content constant and let the model rank versions of the same photograph separately for each distortion type. In \SCtwoFull, we take the visual feature difference between the highest- and lowest-scoring versions in each group and pool these differences across scenes to refine the scoring direction. Without training, human ratings or pristine references, \SCtwo{} improves mean rank correlation with human judgments across five databases for all eight encoders. Providing the distortion order makes little difference on average, whereas mixing scenes removes over half the calibration gain.
\par\noindent Code: \href{https://github.com/xiangjieSui/SC2-IQA}{https://github.com/xiangjieSui/SC2-IQA}.
\end{abstract}
\input{fig-teaser}
\section{Introduction}
No-reference image quality assessment (IQA) aims to predict human ratings without a pristine reference. A frozen vision--language model can do so without training on ratings. It scores a photograph against prompts such as \emph{an in-focus photo} and \emph{a blurry photo}~\citep{wang2023clipiqa}.

However, how much of what the model sees does this score reflect? In Fig.~\ref{fig:selfcal}a, the railing is sharper in image~A. Viewers give image~A a higher quality rating, yet the model assigns a higher score to image~B. One possible explanation is that the model fails to capture the difference in sharpness. Another is that its visual features capture the difference, but the text score fails to reflect it. In the latter case, the information needed to correct the ranking may already reside in the model. Yet relying on its own predictions risks reinforcing the same error. This raises an intriguing question. \emph{Can a frozen model use its own comparisons to recover quality information overlooked by its initial score, without human ratings or pristine references?}

Previous studies have shown that visual embeddings can encode ordinal attributes along linear directions~\citep{sonthalia2025}. Examples at opposite ends of an attribute can reveal such a direction. For image quality, however, identifying these examples is itself a challenge. QualiCLIP exploits known distortion levels during training~\citep{agnolucci2025qualiclip}, while QDA relies on pristine references to establish an ordering~\citep{signal}. Can we dispense with both sources of information?

A natural approach is to let the model select the highest- and lowest-scoring photographs in a collection. Yet a preference for one scene over another can influence which photographs it selects. Our insight is to restrict comparisons to \emph{distorted versions of the same photograph} and let the model \emph{determine their order}. This also lets us ask whether we need extreme distortions once we control for scene content.

Building on this insight, we propose \SCtwoFull. For each scene and distortion type, we subtract the visual features of the lowest-scoring image from those of the highest. The score gap captures only the component of this difference along the text direction. The remaining component may carry quality information that the initial score overlooks. By pooling the full feature differences across scenes and adding the result to the text direction, \SCtwo{} can reinforce recurring quality cues even when the model misranks some pairs (Fig.~\ref{fig:selfcal}a).

\paragraph{Contributions.}
\textbf{(1)}~We introduce \SCtwo{}, a training-free method that uses a frozen model's own comparisons to refine its image quality rankings without human ratings or pristine references.
\textbf{(2)}~We show that self-calibration can amplify score differences even on pure noise. Under a Gaussian model, we establish conditions under which the visual update recovers quality information overlooked by the initial score in expectation.
\textbf{(3)}~We find that keeping the scene constant matters more for calibration than supplying the distortion order. Mixing scenes removes over half the average gain. In pairwise comparisons, changing scenes has a larger cost at adjacent distortion levels than at the extremes.

\section{Related Work}
\label{sec:related}
\paragraph{Ranking directions.}
Models learn to rank images from ratings~\citep{nema2026rank}, pairwise judgments~\citep{parikh2011relative} or ranks~\citep{li2022ordinal,yu2025}. Given examples from opposite ends of an attribute, \citet{sonthalia2025} estimate a \emph{rank axis} by subtracting the two mean feature vectors. We study how to identify the two sets when the only ranking available comes from the score we seek to improve.

\paragraph{Learning from predictions.}
Self-training~\citep{xie2020noisy} and test-time adaptation~\citep{shu2022tpt,karmanov2024tda,zhang2024dpe} use a model's own predictions to improve its performance, at the risk of reinforcing its errors~\citep{arazo2020bias,oymak2021theory,frei2022self}. In IQA, the score gap between two images can widen even when the model still ranks them incorrectly. We study when self-calibration can recover quality information that the initial score overlooks.

\paragraph{Grouping and ordering.}
Grouping helps separate factors of variation~\citep{bouchacourt2018grouped,locatello2020weak} such as scene content and distortion~\citep{madhusudana2022contrique,saha2023reiqa}. In IQA, restricting comparisons to distorted versions of the same photograph holds scene content constant. This constraint alone, however, does not tell us which version looks better.

RankIQA and QualiCLIP use known distortion levels during training~\citep{liu2017rankiqa,agnolucci2025qualiclip}. QDA~\citep{signal} ranks versions of each photograph by similarity to the pristine image (Table~\ref{tab:cues}). We retain the scene information but let the model rank the versions by its own text score~\citep{miyata2023antonym}. We can then change comparison partners while keeping every score the same.

\input{fig-geometry}
\section{Self-Calibration by Comparison}
\label{sec:method}
\SCtwo{} uses the model's text scores to select and order one pair of images in each group. Once we know which image ranks highest and which ranks lowest, we can discard the scores. We use the visual feature differences between the selected images to update the scoring direction (Fig.~\ref{fig:geometry}).

\subsection{Problem Formulation}
Let $\fvec(x)\in\mathbb R^d$ denote the visual feature of image $x$ and $\tvec$ a unit direction defined by text. The initial quality score $T(x)=\tvec^\top\fvec(x)$ depends on a single projection. Our goal is to replace $\tvec$ with a unit direction $\vvec$ that ranks images more consistently with human judgments. Both the image and text encoders remain frozen.

We use $N$ predefined prompt pairs $\{(p_j^+,p_j^-)\}_{j=1}^{N}$ without prompt learning. Each pair contrasts higher and lower image quality, as in \emph{an in-focus photo} and \emph{a blurry photo}. Let $\mathbf e(p)$ be the unit text embedding of prompt $p$. We give each pair equal weight by normalizing its embedding difference:
\begin{equation}
 \tvec_j=U\big(\mathbf e(p_j^+)-\mathbf e(p_j^-)\big),\quad
 \tvec=U\Big(\sum_{j=1}^{N}\tvec_j\Big).
 \label{eq:text}
\end{equation}
Here $\|\cdot\|$ denotes the Euclidean norm and $U(\mathbf y)=\mathbf y/\|\mathbf y\|$ for $\mathbf y\ne\mathbf 0$, with $U(\mathbf 0)=\mathbf 0$. The sum in Eq.~\eqref{eq:text} is nonzero for every encoder we evaluate.

\subsection{Selecting Visual Comparisons}
Comparing the birds and the building in Fig.~\ref{fig:geometry}a would confound distortion with scene content. We form $C$ groups by source photograph and distortion type to compare different degrees of the same impairment within a scene. We need no human ratings, pristine references or severity labels.

To capture the full range of text scores in each group $\mathcal G_c$ with one pair, we select the highest- and lowest-scoring images:
\begin{equation}
 x_c^{\mathrm{H}}=\argmax_{x\in\mathcal G_c} T(x),\qquad
 x_c^{\mathrm{L}}=\argmin_{x\in\mathcal G_c} T(x).
 \label{eq:endpoints}
\end{equation}
The selection depends only on the relative ordering within each group, so scores need not be comparable across scenes. A large score difference, however, does not guarantee that viewers prefer $x_c^{\mathrm{H}}$ to $x_c^{\mathrm{L}}$.

\subsection{Calibrating the Ranking Direction}
What can a pair tell us beyond its score gap? It can reveal how the images differ along feature directions that the text score ignores. To see this, we decompose the visual feature difference $\dvec_c=\fvec(x_c^{\mathrm{H}})-\fvec(x_c^{\mathrm{L}})$ into two components, one parallel and the other orthogonal to the text direction $\tvec$:
\begin{equation}
 \dvec_c=R_c\tvec+\dvec_c^\perp,\qquad \tvec^\top\dvec_c^\perp=0,
 \label{eq:pair_decomposition}
\end{equation}
where $R_c=T(x_c^{\mathrm{H}})-T(x_c^{\mathrm{L}})=\tvec^\top\dvec_c\geq 0$ is the within-group score range. Adding the parallel component $R_c\tvec$ alone preserves all rankings. We retain it to limit how far $\dvec_c^\perp$ can rotate $\tvec$ (Section~\ref{sec:margin}).

A single pair cannot tell us whether this rotation will improve quality rankings in other scenes. We therefore pool the full feature differences across groups. Quality cues that recur across scenes can reinforce one another, while scene-specific changes may cancel.

The less the feature differences agree in direction, the smaller the visual update should be. Yet even when the feature differences nearly cancel, normalizing their sum to unit norm would give the small remainder as much weight as $\tvec$. We therefore divide the sum by the total feature distance $S$ across pairs (Fig.~\ref{fig:geometry}b):
\begin{equation}
 \mvec=\frac{1}{S}\sum_c\dvec_c,\qquad
 S=\sum_c\|\dvec_c\|.
 \label{eq:mean}
\end{equation}
If $S=0$, we set $\mvec=\mathbf 0$. Otherwise, each direction $U(\dvec_c)$ receives a weight of $\|\dvec_c\|/S$ based on feature distance, not the score gap. The update norm $\|\mvec\|$ reaches one when all nonzero differences point in the same direction and decreases as they cancel. To preserve this effect, we normalize only the sum of $\tvec$ and $\mvec$ (Fig.~\ref{fig:geometry}c). Replacing $\tvec$ with the resulting direction $\vvec$ in the initial scoring rule gives the calibrated quality score for a new image $x$ (Fig.~\ref{fig:geometry}d):
\begin{equation}
 \vvec=U(\tvec+\mvec),\qquad Q(x)=\vvec^\top\fvec(x).
 \label{eq:predict}
\end{equation}
We compute $\vvec$ once per encoder and score each new image independently at test time.

Agreement across groups need not imply agreement with viewers. Section~\ref{sec:analysis} examines when the update can recover quality cues that the text score misses.

\section{Theoretical Analysis}
\label{sec:analysis}
Herein, we distinguish score amplification from the recovery of quality information. \SCtwo{} can widen score ranges even on pure noise. Under an isotropic Gaussian model, we show when the expected residual recovers the quality component that the text score misses. We then examine how grouping shapes the visual update.

\subsection{What Does Calibration Amplify?}
\label{sec:margin}
Let $F(\mathbf w)$ be the sum of the score ranges across calibration groups for a unit scoring direction $\mathbf w$:
\begin{equation}
 F(\mathbf w)=\sum_c\max_{x,y\in\mathcal G_c}
 \mathbf w^\top\big(\fvec(x)-\fvec(y)\big).
 \label{eq:total_range}
\end{equation}
The pair selected by $\tvec$ remains a candidate in Eq.~\eqref{eq:total_range} after calibration. The new range in group $c$ is therefore at least $\vvec^\top\dvec_c$, even if other images now rank first or last. Summing these bounds and using Eq.~\eqref{eq:predict} yields (Appendix~\ref{app:amplify}):
\begin{equation}
 F(\vvec)-F(\tvec)\geq \tfrac{S}{2}\|\vvec-\tvec\|^2.
 \label{eq:amplification}
\end{equation}
Since $S>0$ whenever the scoring direction changes, any rotation by \SCtwo{} strictly increases the total score range, even on pure noise. Some individual ranges may shrink. A wider total range alone does not imply better rankings.

To see how calibration can change a ranking, we extend the decomposition of individual feature differences in Eq.~\eqref{eq:pair_decomposition} to the pooled visual update in Eq.~\eqref{eq:mean}. For $S>0$, we obtain
\begin{equation}
 \mvec=\beta\tvec+\rvec,\qquad
 \beta=\frac{F(\tvec)}{S}\geq 0,\quad \rvec=\proj\mvec ,
 \label{eq:selection}
\end{equation}
where $\proj=\Id-\tvec\tvec^\top$ projects orthogonally to $\tvec$. Factoring out $1+\beta$ from $\tvec+\mvec$ gives
\begin{equation}
 \vvec=U\left(\tvec+\frac{\rvec}{1+\beta}\right).
 \label{eq:rotate}
\end{equation}
The orthogonal residual $\rvec$ determines which way $\tvec$ turns. For a given nonzero residual, a larger parallel component $\beta\tvec$ reduces the rotation angle. To reverse a ranking, the residual must favor the lower-scoring image enough to overcome the initial gap (Appendix~\ref{app:amplify}). Section~\ref{sec:decisions} examines which reversals correct errors.

\subsection{When Is the Residual Informative?}
\label{sec:model}
\begin{table*}[t]
\centering
\tableformat
\caption{Mean SRCC\,/\,PLCC ($\uparrow$) over eight encoders on CSIQ~\citep{larson2010csiq}, KADID-10k~\citep{lin2019kadid}, LIVE Challenge~\citep{ghadiyaram2015database}, KonIQ-10k~\citep{hosu2020koniq} and SPAQ~\citep{fang2020spaq}. In \emph{Text + random signs}, we independently reverse each pair selected by \SCtwo{} with probability $1/2$. Bold marks the best score per metric and column.}
\label{tab:quality}
\small
\begin{tabular*}{\textwidth}{@{\extracolsep{\fill}}lccccc!{\hspace{3pt}}c@{}}
\iqsplit{Scoring direction}
\tableinput tab-main.tex
\bottomrule
\end{tabular*}
\end{table*}

For a reversal to correct an error, the residual must favor the better image. Linear projections of visual features can capture ordinal attributes~\citep{sonthalia2025}, including image quality~\citep{nema2026rank}. We study this possibility in an idealized model. For image $i$ in group $c$, we assume
\begin{equation}
 \fvec(x_{ci})=\mathbf b_c+q_{ci}\mathbf u+\boldsymbol\epsilon_{ci},
 \quad \boldsymbol\epsilon_{ci}\overset{\mathrm{iid}}{\sim}\mathcal N(\mathbf 0,\sigma^2\Id).
 \label{eq:model}
\end{equation}
We treat $\tvec$, the group assignments, the shared offsets $\mathbf b_c$ and the quality values $q_{ci}$ as given. The expectation below is over the noise, including its effect on endpoint selection. Quality may depend on scene content. We assume that a change in quality shifts the mean feature along the same unit direction $\mathbf u$ in every group. Isotropy and Gaussianity make the noise orthogonal to $\tvec$ independent of the scores used for selection.

Let $a=\tvec^\top\mathbf u$. For two images in the same group with $q_{ci}>q_{cj}$, the offset cancels. The score difference $T(x_{ci})-T(x_{cj})$ is Gaussian with mean $a(q_{ci}-q_{cj})$. Thus, for $a>0$, the text score ranks the better image first with probability greater than $1/2$ (Appendix~\ref{app:alignment}). Yet for $0<a<1$, it misses the component $\proj\mathbf u$ of the quality direction.

\begin{proposition}[Quality Information in the Residual]
\label{prop:perp}
Under Eq.~\eqref{eq:model}, suppose $\sigma>0$, $0<a<1$, and each group contains at least two images. Then
\begin{equation}
 \mathbb E[\rvec]=\kappa\,U(\proj\mathbf u),
 \label{eq:expect}
\end{equation}
where $\kappa>0$ if quality varies within at least one group and $\kappa=0$ otherwise.
\end{proposition}

Proposition~\ref{prop:perp} explains how imperfect rankings can reveal what the text score misses. Even if the model misranks some pairs, the expected residual points along $\proj\mathbf u$ when quality varies \emph{within} groups. If all versions in each group have equal quality, the expected residual vanishes no matter how much quality varies \emph{between} groups.

Why does this signal survive ranking errors? Consider two images of unequal quality at the top and bottom of a group. Fix the sorted scores, the images at intermediate ranks and the total feature distance from the other groups. Under Eq.~\eqref{eq:model}, the better image is more likely to occupy the top position because $a>0$.

Before normalization, the mean orthogonal difference is the signed quality gap times $\proj\mathbf u$, since selection is independent of the orthogonal noise. Swapping the endpoint scores reverses this gap but preserves the score range. By symmetry, the two orders still give equal and opposite mean contributions to $\rvec$ after division by $S$. The order that contributes along $\proj\mathbf u$ occurs more often, so the signal survives averaging (Appendix~\ref{app:perpproof}). Correlated noise can bias $\rvec$ even at equal quality (Appendix~\ref{app:aniso}).

\paragraph{When does a particular update help?}
Proposition~\ref{prop:perp} describes an expectation. On a given set of images, the residual may point in the wrong direction, or the update may turn $\tvec$ too far. For $\theta=\arccos(\tvec^\top\vvec)>0$, alignment with $\mathbf u$ improves exactly when
\begin{equation}
 \vvec^\top\mathbf u>a
 \quad\Longleftrightarrow\quad
 U(\rvec)^\top\mathbf u>a\tan(\theta/2).
 \label{eq:alignment}
\end{equation}
The farther $\tvec$ turns, the more closely $\rvec$ must align with $\mathbf u$. Even if $\rvec$ points along $\proj\mathbf u$, improvement requires $\theta$ to be less than twice the initial angle between $\tvec$ and $\mathbf u$. Better initial alignment thus leaves less room to turn.

Under Eq.~\eqref{eq:model}, better alignment increases the probability of correctly ranking a new within-group pair of unequal quality (Appendix~\ref{app:alignment}). This need not hold across scenes. Quality directions may also vary with content and distortion type. Table~\ref{tab:quality} tests whether calibration on synthetic distortions transfers to photographs with authentic distortions.

To isolate the effect of the rotation angle, we halve $\mvec$ while preserving the direction of $\rvec$. This smaller rotation avoids the four declines in rank correlation reported in Section~\ref{sec:gain} but yields a smaller mean gain (Appendix~\ref{app:controls}).

\subsection{Why Do Comparison Partners Matter?}
\label{sec:identity}
Grouping affects the direction of the visual update through \emph{endpoint selection}. Once the model has chosen the highest- and lowest-scoring images, pairing them differently can change only the norm of the update.

Suppose we exchange the lowest-scoring images across scenes \emph{after} selection. The offsets $\mathbf b_c$ no longer cancel within each pair, but they still cancel in the sum. Each winner enters once with a plus sign and each loser once with a minus sign. Only the sum of feature distances $S$ can change (Appendix~\ref{app:partners}). If we exchange partners \emph{before} selection, the same image can win against one partner and lose against another without any change in its score. Section~\ref{sec:partners} tests these two cases separately.

\section{Experiments}
\label{sec:experiments}

\subsection{Experimental Setup}
\label{sec:setup}
We compare $T(x)$ and $Q(x)$ on identical features. In TID2013~\citep{ponomarenko2015tid}, $T(x)$ ranks five images per scene and distortion type.

All eight encoders share $N=16$ equally weighted prompt pairs (Tables~\ref{tab:full} and~\ref{tab:prompt_families}), without image-based reweighting~\citep{allingham2023zpe}. At calibration and test time, we cap the short side at $448$ pixels without upsampling or changing aspect ratio. We average the unit embeddings of the full image and its four quadrants without renormalizing.

\paragraph{Evaluation.}
We calibrate each encoder once on all $600$ groups and use the same $\vvec$ on five databases. CSIQ~\citep{larson2010csiq} and KADID-10k~\citep{lin2019kadid} contain synthetic distortions. LIVE Challenge~\citep{ghadiyaram2015database,ghadiyaram2016live}, KonIQ-10k~\citep{hosu2020koniq} and SPAQ~\citep{fang2020spaq} contain authentic distortions. We compute Spearman (SRCC) and Pearson (PLCC) correlations directly with mean opinion scores (MOS), oriented so higher is better, and average equally across databases.

\begin{table*}[!t]
\centering
\tableformat
\caption{IQA without training on human ratings. Bold and underline mark first and second place per metric (SRCC\,/\,PLCC~$\uparrow$). RN50 and ViT-L/14 use CLIP~\citep{radford2021clip}. $^\dagger$HIFC-IQA uses test images to filter its gallery. Inputs: Appendix~\ref{app:protocol}. Speed: Table~\ref{tab:fps}.}
\label{tab:external}
\footnotesize
\begin{tabular*}{\linewidth}{@{\extracolsep{\fill}}lccccc!{\hspace{3pt}}c@{}}
\iqsplit{Method}
\tableinput tab-external.tex
\bottomrule
\end{tabular*}
\end{table*}
% Queue the full-width plot before the short text area on the comparison page.
% Panels (a,b): fig-reversals.csv. Panel (c): fig-all_pairs.csv via build_all_pairs.py.
\begin{figure*}[!t]
\centering
\begin{tikzpicture}[x=1pt,y=1pt,font=\footnotesize,inner sep=0pt,
 head/.style={font=\small\bfseries},
 axisline/.style={line width=.52pt,black!78},
 refline/.style={line width=.36pt,black!15},
 markline/.style={line width=1.05pt,line cap=round}]
% Only panel (b) uses the first bin in (a).
\node[head] at (65,137) {(a) Which pairs switch order?};
\node[head] at (192,137) {(b) Do the changes help?};
\node[head] at (374,137) {(c) All pairs: mean accuracy over five databases (\%)};
\foreach \leftedge in {26,152}{
 \begin{scope}[shift={(\leftedge,30)}]
 \foreach \v in {0,5,10,15,20,25}{
  \draw[refline] (0,{3.80*\v})--(98,{3.8*\v});
  \node[anchor=east] at (-4,{3.8*\v}) {$\v$};}
 \draw[axisline] (0,95)--(0,0)--(98,0);
 \foreach \i in {1,...,5}{\draw[axisline] ({-10+19.7*\i},0)--++(0,-2);}
 \node at (10,-8) {Small};
 \node at (88,-8) {Large};
 \end{scope}}
\node[rotate=90] at (6,77.5) {Share of pairs (\%)};
\node at (75,8) {Initial text score gap};
\node at (201,8) {Human rating gap};
\begin{scope}[shift={(26,30)}]
\foreach \i/\v/\lo/\hi in {1/23.00761/22.23469/23.84920,2/4.29454/3.84943/4.77137,3/1.01048/0.84213/1.20927,4/0.30876/0.24632/0.37245,5/0.03743/0.01532/0.06528}{
 \pgfmathsetmacro{\posx}{-10+19.7*\i}
 \ifnum\i=1\def\tone{blueaxis}\else\def\tone{coldgray!70}\fi
 \fill[\tone] (\posx-6.2,0) rectangle (\posx+6.2,{3.8*\v});
 \draw[ink,line width=.7pt] (\posx,{3.8*\lo})--(\posx,{3.8*\hi});
 \draw[ink,line width=.7pt] (\posx-2,{3.8*\lo})--++(4,0) (\posx-2,{3.8*\hi})--++(4,0);
 \ifnum\i>1\node at (\posx,{3.8*\hi+6}) {$\pgfmathprintnumber[fixed,precision=2]{\v}$};\fi}
\draw[blueaxis,-{Stealth[length=3pt,width=3pt]},line width=.7pt] (26,72)--(18,72);
\node[blueaxis,anchor=west] at (29,72) {$23.01\%$ reversed};
\end{scope}
\begin{scope}[shift={(152,30)}]
\foreach \j/\v/\lo/\hi [remember=\j as \prevj,remember=\v as \prevv] in {1/12.34717/11.29491/13.47307,2/14.60902/13.41790/15.83159,3/15.81823/14.60049/17.01456,4/18.80783/17.49116/20.13091,5/21.56413/20.10464/23.18814}{
 \pgfmathsetmacro{\posx}{-10+19.7*\j}
 \ifnum\j>1
 \draw[markline,pine] ({-10+19.7*\prevj},{3.8*\prevv})--(\posx,{3.8*\v});
 \fi
 \draw[pine,line width=.68pt] (\posx,{3.8*\lo})--(\posx,{3.8*\hi})
    (\posx-2,{3.8*\lo})--++(4,0) (\posx-2,{3.8*\hi})--++(4,0);
 \fill[pine] (\posx,{3.8*\v}) circle (2.1pt);
}
\foreach \j/\v/\lo/\hi [remember=\j as \prevj,remember=\v as \prevv] in {1/9.64798/8.82214/10.55418,2/7.35967/6.73248/7.98071,3/6.31713/5.68310/6.96956,4/5.02012/4.35854/5.68785,5/3.79608/3.25019/4.38350}{
 \pgfmathsetmacro{\posx}{-10+19.7*\j}
 \ifnum\j>1
 \draw[markline,rust,dashed] ({-10+19.7*\prevj},{3.8*\prevv})--(\posx,{3.8*\v});
 \fi
 \draw[rust,line width=.68pt] (\posx,{3.8*\lo})--(\posx,{3.8*\hi})
    (\posx-2,{3.8*\lo})--++(4,0) (\posx-2,{3.8*\hi})--++(4,0);
 \draw[rust,fill=white,line width=.84pt] (\posx-1.8,{3.8*\v-1.8}) rectangle ++(3.6,3.6);
}
\node[anchor=west,pine] at (6,85) {Errors fixed};
\node[anchor=west,rust] at (6,10) {New errors};
\end{scope}
\begin{scope}[shift={(264,0)}]
  \node[anchor=west] at (0,116.5) {Encoder};
  \foreach \col/\word/\sym in {67/Text/{\tvec},98/Visual/{\mvec},139/Residual/{\rvec=\mvec-\beta\tvec},195/Calibrated/{\vvec\propto\tvec+\mvec}}{
    \node at (\col,122) {\word};
    \node at (\col,111.7) {$\sym$};}
  \draw[axisline] (0,105.5)--(221,105.5);
  \draw[axisline] (0,4)--(221,4);
  \draw[black!50,thin] (0,16.5)--(221,16.5);
  \newcommand{\pairrow}[6]{%
    \begin{scope}[shift={(0,#1)}]
      \fill[pine!14] (165.5,-5.1) rectangle ++(55,10.2);
      \node[anchor=west] at (0,0) {#2};
      \node at (67,0) {$#3$};
      \node at (98,0) {$#4$};
      \node at (139,0) {$#5$};
      \node at (195,0) {$#6$};
    \end{scope}}
  \input{fig-all_pairs_rows}
\end{scope}
\end{tikzpicture}
\caption{\textbf{Calibration gives the highest mean pair accuracy for each encoder.} (a) Reversal rates by absolute text score gap for $20{,}041$ KADID-10k pairs sharing a scene and distortion type. (b) We split the closest fifth by the absolute gap in human ratings. Both panels show means over eight encoders with $95\%$ scene bootstrap intervals. (c) We average accuracy equally over five databases, using all pairs with unequal mean ratings within each. Prediction ties earn half credit. Bold marks row maxima.}
\label{fig:ranking}
\end{figure*}

\subsection{Effectiveness of Self-Calibration}
\label{sec:gain}
\SCtwo{} improves mean SRCC for all eight encoders and raises SRCC in $36$ of $40$ encoder--database pairs (Fig.~\ref{fig:gain}). Adding quadrants improves the initial score but barely changes the mean gain from calibration: $0.073$ for full images alone and $0.075$ for five views (Table~\ref{tab:views}c).

\paragraph{What does the visual update add?}
On LIVE Challenge and KonIQ-10k, $\mvec$ alone trails $\tvec$ in mean SRCC, yet their sum outperforms both (Table~\ref{tab:quality}). This advantage holds in $34$ of $40$ settings. The order matters: randomizing the signs of the same feature differences removes the mean gain. Even with four prompt pairs, \SCtwo{} achieves higher mean SRCC than the initial score with all $16$ (Fig.~\ref{fig:bank}).

\paragraph{Limits of score amplification.}
For ViT-L/14~\citep{radford2021clip} and EVA-02~\citep{eva02}, calibration more than doubles the total score range $F$ on TID2013 (Eq.~\eqref{eq:amplification}). Yet for both encoders, SRCC rises on SPAQ and falls on LIVE Challenge and KonIQ-10k.

\subsection{Comparison with Existing Methods}
Among the configurations in Table~\ref{tab:external}, \SCtwo{} with ViT-L/14 has the highest five-database means. It leads Q-Debias~\citep{chen2026qdebias} in SRCC on both synthetic databases but trails it on all three authentic ones. Omitting either synthetic database reverses their order in mean SRCC (Appendix~\ref{app:protocol}).

QDA~\citep{signal} ranks images by similarity to pristine references. With five test views, it leads \SCtwo{} in mean SRCC on RN50 but trails it on ViT-L/14 (Table~\ref{tab:views}a). The data and scoring rules also differ. Section~\ref{sec:selection} compares reference similarity and text scores on the same groups.

\subsection{When Does Calibration Correct a Ranking?}
\label{sec:decisions}
On $20{,}041$ KADID-10k pairs that share a scene and distortion type but differ in MOS, every encoder corrects more errors than it introduces (Appendix~\ref{app:reversals}). Small initial gaps make rankings easier to reverse (Eq.~\eqref{eq:reversal}). The $20\%$ of pairs with the smallest text score gaps account for $82.5\%$ of reversals on average (Fig.~\ref{fig:ranking}a).

A near tie for the model need not be a near tie for viewers. Within this $20\%$, the reversal rate varies little across MOS gap quintiles (Fig.~\ref{fig:ranking}b). Yet the gain in pair accuracy rises from $2.7$ to $17.8$ percentage points as more reversals correct errors and fewer introduce them.

On all unequal-MOS pairs (Fig.~\ref{fig:ranking}c), $\rvec$ trails $\tvec$ for five encoders. Their combination (Eq.~\eqref{eq:rotate}) leads for all eight on average and beats $\mvec$ in $37$ of $40$ settings.

\section{What Makes a Comparison Informative?}
\label{sec:groups}
\subsection{Which Matters More: Grouping or Ordering?}
\label{sec:selection}
On TID2013~\citep{ponomarenko2015tid}, we can change which images rank first and last in two ways: regroup the images without changing their scores, or change the ranking rule within each group.

We first keep every text score unchanged. Each group contains one image at each of five levels of a single distortion. Drawing the five images from different scenes instead of one removes $56.7\%$ of the mean SRCC gain over the initial score (Table~\ref{tab:selection}). Keeping the scene constant helps in $38$ of $40$ settings (Table~\ref{tab:bygroup}b). We next keep the $600$ single-scene groups unchanged. Selecting the two endpoints by text score, known severity or similarity to the pristine image gives mean SRCCs within $0.003$ of one another. The known order helps both CLIP encoders slightly (Table~\ref{tab:selectionclip}).

\begin{table}[!t]
\centering
\tableformat
\caption{\textbf{Holding the scene constant matters more than knowing the distortion order.} Each group spans five levels of one distortion. Means cover eight encoders and five databases ($20$ draws in row one). Shading marks \SCtwo{}. Bold marks column maxima.}
\label{tab:selection}
\small
\setlength{\tabcolsep}{0pt}
\begin{tabular}{w{l}{.335\linewidth}w{l}{.355\linewidth}w{c}{.155\linewidth}w{c}{.155\linewidth}}
\toprule
Calibration group & Ranking cue & SRCC\,$\uparrow$ & PLCC\,$\uparrow$\\
\midrule
\tableinput tab-selection.tex
\bottomrule
\end{tabular}
\end{table}

Grouping by scene also helps with three public prompt pools (Table~\ref{tab:publicgroups}). The effect persists for \QDASC{}, which uses the pairs selected by \SCtwo{} to form QDA's two prototypes~\citep{signal} (Table~\ref{tab:groups}).

\subsection{How Many Scenes Do We Need?}
\begin{figure}[t]
\centering
\includegraphics[width=\linewidth]{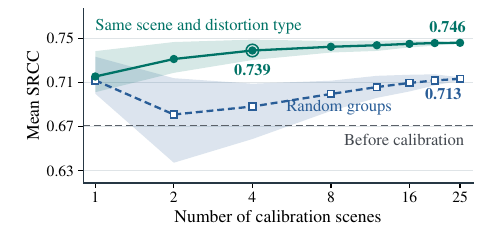}
\caption{\textbf{Grouping by scene and distortion type with four scenes beats random grouping with all $25$ on average.} Both rules use the same $120$ TID2013 images per scene. Lines average SRCC over eight encoders, five databases and $100$ draws. Bands span the $5$th to $95$th percentiles across draws.}
\label{fig:scenes}
\end{figure}

With one scene, even random groups share the same content. Adding a second scene lowers mean SRCC for random groups but raises it for groups that share a scene and distortion type (Fig.~\ref{fig:scenes}). With just four scenes, such groups recover $90.7\%$ of the mean gain from all $25$ and outperform random grouping with all $25$ (Table~\ref{tab:scene_counts}).

\suppressfloats[t]

Would more pairs per group help? After scoring all five images, \SCtwo{} uses only the endpoints. A covariance estimate weights all ten feature differences by their signed score gaps. We now vary the number of groups, with each rule setting its own rotation angle. Covariance leads with one or two groups. From four groups on, mean SRCC differs by less than $0.002$ (Table~\ref{tab:withincov}).

\input{fig-grid}
\subsection{Why Do Comparison Partners Matter?}
\label{sec:partners}
The rank axis estimated from extreme examples is the normalized difference of two feature means~\citep{sonthalia2025}. Once the two sets are given, pairing their members differently leaves both means unchanged. In \SCtwo{}, the comparison partner can determine which set an image enters.

In Fig.~\ref{fig:grid}a, the blurrier island loses to the sharper island but beats the sharper wall. Its score stays the same, yet its features enter Eq.~\eqref{eq:mean} with opposite signs.

We swap the lower-scoring images across scenes within each distortion type (Table~\ref{tab:stage}). Keeping the original winners can change only the norm of $\mvec$ (Section~\ref{sec:identity}). Mean SRCC falls for \SCtwo{} but stays unchanged for \QDASC{}, whose prototypes depend only on the two means. Reranking the pairs lowers mean SRCC for both rules.

\subsection{Are Easier Comparisons More Informative?}
To test whether easier pairs also help calibration, we vary the gap in distortion levels. At each gap, we swap the more distorted images across scenes within each distortion type before ranking. We hold each encoder's rotation angle at its value for five-image groups to isolate the effect of direction.

Models follow the distortion order more often across scenes at the extremes than within a scene at adjacent levels ($84.0\%$ vs.\ $81.7\%$, Fig.~\ref{fig:grid}b). Yet the within-scene pairs yield higher mean SRCC for all eight encoders at a fixed angle (Fig.~\ref{fig:grid}c) and for six with the default update.

\emph{Wider gaps help most across scenes.} At a fixed angle, moving from adjacent levels to the extremes raises mean SRCC by $0.069$ across scenes but only $0.003$ within scenes. With the default update, swapping partners costs $0.056$ in mean SRCC at adjacent levels and $0.012$ at the extremes. The former loss exceeds the latter in all $40$ encoder--database combinations (Tables~\ref{tab:inter} and~\ref{tab:gap}).

\paragraph{Why are adjacent levels more sensitive?}
After the swap in Fig.~\ref{fig:grid}a, both island images enter the sum with a plus sign and both wall images with a minus sign. A preference for one scene can thus survive pooling. We compare the residual $\rvec$ with two directions, one estimated from scene variation at a given distortion type and level, the other fitted to human ratings. Neither enters calibration (Appendix~\ref{app:directionbias}).

Swaps turn $\rvec$ toward scene variation at both gaps. Its alignment with the direction fitted to ratings weakens at adjacent levels but barely changes at the extremes (Fig.~\ref{fig:bias}). The larger mean loss at adjacent levels persists on KADIS~\citep{lin2019kadid} (Table~\ref{tab:source}). At fixed levels and type, smaller MOS gaps do not reliably predict larger losses (Table~\ref{tab:mos}).

\section{When Does \SCtwo{} Transfer Beyond IQA?}
\label{sec:generalization}
\label{sec:other}
Holding a scene constant can isolate changes in quality but mask variation in other attributes. We apply Eq.~\eqref{eq:mean} with predefined prompts and no prompt learning (Table~\ref{tab:transfer}). In larger groups, we compare mean features of the top and bottom fifths by text score (Appendix~\ref{app:other}).

\suppressfloats[t]
\begin{table}[t]
\centering
\tableformat
\caption{\textbf{Transfer beyond IQA.} On FSC147, all eight encoders improve on pooled pairs, but only two improve within classes. We calibrate counting on shapes or, for FSC147, on photographs grouped by class. Bold marks the higher mean over eight encoders. \emph{Improved} counts encoders that benefit.}
\label{tab:transfer}
\small
\renewcommand{\groupheading}[2]{\rowcolor{tablegray}\multicolumn{#1}{l}{\textbf{#2}}\\}
\begin{tabular*}{\linewidth}{@{\extracolsep{\fill}}lccc@{}}
\toprule
Task & Initial & Calibrated & Improved\\\midrule
\tableinput tab-transfer_main.tex
\bottomrule
\end{tabular*}
\end{table}

\textbf{(1)~Scene attributes.} We group frames from Transient Attributes~\citep{laffont2014} by camera and measure mean average precision (mAP) on unseen cameras and SUN Attributes~\citep{sunattr}.
\textbf{(2)~Shoe attributes.} We calibrate within shoe types on WhittleSearch~\citep{whittle} and test on UT-Zappos50K~\citep{zappos,semjitter}, then reverse their roles.
\textbf{(3)~Controlled counting.} We vary the number of circles or squares at constant object size or total area (Fig.~\ref{fig:count-examples}).
\textbf{(4)~Counting in photographs.} We calibrate on shapes and test on CountBench~\citep{countbench}, CARPK~\citep{carpk} and FSC147~\citep{fsc147}. We also calibrate on FSC147 training photos grouped by class without using counts. We report pair accuracy for shoes and counting.

\paragraph{Which attributes benefit?}
For every encoder, calibration raises mAP on unseen cameras but lowers it on SUN. Mean accuracy also falls on both shoe benchmarks (Table~\ref{tab:other}). Yet on SUN, all eight encoders improve on \emph{snow} and decline on \emph{flowers}. Across frames from the same camera, ratings vary nearly three times as much for snow as for flowers. Across $14$ shared attributes, this variation correlates strongly with gains in average precision on SUN (Spearman's $\rho=0.947$) but weakly on unseen cameras ($\rho=0.147$). The tests differ in both prompts and images.

\paragraph{Which comparisons improve?}
Calibration on shapes helps seven encoders on CountBench but gives no mean gain on CARPK or FSC147. On FSC147, calibrating on photographs improves pooled accuracy for all eight encoders. Cross-class pairs account for $92\%$ of the comparisons and $97\%$ of the gain. Giving each class equal weight, mean within-class accuracy falls by $0.003$.

\section{Conclusion}
In Fig.~\ref{fig:selfcal}a, ViT-L/14 initially favors the blurrier photograph of the bridge. After calibration on other scenes, it ranks the two images in agreement with viewers, using exactly the same visual features. The text score can help identify informative comparisons even when it overlooks quality cues in those features.

For IQA, keeping the scene constant helped more on average than supplying the distortion order. It also made comparisons between adjacent distortion levels nearly as useful as those between the extremes. For an attribute that varies mainly across scenes, however, the same restriction can remove the signal itself. What we hold constant should depend on what we want to rank.

\clearpage

\FloatBarrier
\bibliographystyle{icml2027}
\bibliography{paper_refs}
\clearpage
\onecolumn
\appendix
% Number figures, tables and equations separately in each appendix.
\counterwithin{figure}{section}
\counterwithin{table}{section}
\counterwithin{equation}{section}
\section{Theoretical Analysis and Proofs}
\label{app:proof}
\subsection{Score amplification and ranking reversals}
\label{app:amplify}
\paragraph{A lower bound on the total range.}
If $S=0$, then $\vvec=\tvec$. For $S>0$, the pairs selected by $\tvec$ give $F(\mathbf w)/S\geq\mathbf w^\top\mvec$ for any unit $\mathbf w$, with equality at $\tvec$ even for ties. Subtracting $\tfrac12\|\mathbf w-\tvec\|^2$ from the lower bound gives $\mathbf w^\top(\tvec+\mvec)-1$, maximal at $\vvec$ by Eq.~\eqref{eq:predict}. Comparing the penalized bound at $\vvec$ and $\tvec$ yields
\begin{equation}
 F(\vvec)-F(\tvec)\geq S(\vvec-\tvec)^\top\mvec
 \geq \tfrac S2\|\vvec-\tvec\|^2 .
 \label{eq:amplification_proof}
\end{equation}

\paragraph{Relation to $\ell_1$-PCA.}
For two images per group with feature difference $\boldsymbol\delta_c$ in either order, $F(\mathbf w)=\sum_c|\mathbf w^\top\boldsymbol\delta_c|$ is the one-component $\ell_1$-PCA objective without recentering~\citep{kwak2008l1}. Larger groups contribute their largest absolute projection. With unique endpoints, the gradient of $F$ on the unit sphere at $\tvec$ is $\proj\sum_c\dvec_c=S\rvec$. \SCtwo{} takes one step from $\tvec$ by maximizing the penalized bound. It need not maximize $F$.

\paragraph{Reversing a ranking.}
Suppose $T(x)>T(y)$. Omitting the common positive normalization factor in Eq.~\eqref{eq:rotate} gives
\begin{equation}
 Q(y)>Q(x)\quad\Longleftrightarrow\quad
 \rvec^\top\big(\fvec(y)-\fvec(x)\big)>(1+\beta)\big(T(x)-T(y)\big).
 \label{eq:reversal}
\end{equation}
For a given $\beta$ and residual contribution, a smaller initial gap makes a reversal easier. The condition is the same whether the reversal corrects an error or introduces one.

\subsection{Proof of Proposition~\ref{prop:perp}}
\label{app:perpproof}
\paragraph{Conditioning on the scores.}
The denominator $S$ in Eq.~\eqref{eq:mean} depends on the same feature differences as the numerator. To account for this dependence, fix $S_{-c}=\sum_{k\ne c}\|\dvec_k\|$, which is independent of group $c$. Suppress $c$ and let $\mathbf s=(T(x_i))_i$ list the scores in image order. The indices $H,L$ of the highest and lowest scores are unique almost surely. Let $R=T(x_H)-T(x_L)$ and $\delta=q_H-q_L$ be the score range and the signed quality difference. The orthogonal noise is independent of the scores under Eq.~\eqref{eq:model}. Thus, conditional on $\mathbf s$,
\begin{equation}
 \dvec=R\tvec+\delta\proj\mathbf u+\boldsymbol\eta,\qquad
 \boldsymbol\eta\sim\mathcal N(\mathbf 0,2\sigma^2\proj).
 \label{eq:conditional_difference}
\end{equation}
Let $\mathbf n=U(\proj\mathbf u)$ and write $\boldsymbol\eta=\eta_1\mathbf n+\boldsymbol\eta_2$, where $\boldsymbol\eta_2$ is orthogonal to $\mathbf n$. For a scalar shift $z$ along $\mathbf n$, the displacement length is $\ell(z)=\sqrt{R^2+(z+\eta_1)^2+\|\boldsymbol\eta_2\|^2}$. By reflection symmetry in $\boldsymbol\eta_2$, the expected contribution of this group is
\begin{equation}
 \mathbb E\left[\frac{\proj\dvec}{S_{-c}+\|\dvec\|}\,\middle|\,\mathbf s,S_{-c}\right]
 =\mathbf n\,\psi(\delta\|\proj\mathbf u\|),\qquad
 \psi(z)=\mathbb E_{\boldsymbol\eta}\left[\frac{z+\eta_1}{S_{-c}+\ell(z)}\right].
 \label{eq:psi}
\end{equation}
For fixed $R$ and $S_{-c}$, symmetry makes $\psi$ odd. It is strictly increasing because for every noise realization,
\begin{equation}
 \frac{\mathrm d}{\mathrm dz}\frac{z+\eta_1}{S_{-c}+\ell(z)}
 =\frac{S_{-c}\ell(z)+R^2+\|\boldsymbol\eta_2\|^2}
 {\ell(z)(S_{-c}+\ell(z))^2}>0.
 \label{eq:psi_derivative}
\end{equation}

\paragraph{Which endpoint has higher quality?}
Now fix the sorted scores, the identities at all interior positions and $S_{-c}$. Let $s_+$ and $s_-$ be the largest and smallest scores. The two remaining images $i,j$ can occupy these two positions in either order. Label them so that $q_i\geq q_j$, hence $\Delta=q_i-q_j$. Their score means are $\mu_i=\tvec^\top\mathbf b+aq_i$ and $\mu_j=\tvec^\top\mathbf b+aq_j$. With $\phi_\sigma$ the density of $\mathcal N(0,\sigma^2)$, the conditional odds of assigning $i$ to the top position are
\begin{equation}
 \frac{\phi_\sigma(s_+-\mu_i)\phi_\sigma(s_--\mu_j)}
      {\phi_\sigma(s_+-\mu_j)\phi_\sigma(s_--\mu_i)}
 =\exp\left(\frac{aR\Delta}{\sigma^2}\right).
 \label{eq:endpoint_odds}
\end{equation}
The signed gap is $\Delta$ in this assignment and $-\Delta$ in the other. Since $\psi$ is odd, averaging Eq.~\eqref{eq:psi} over the two assignments gives the following component along $\mathbf n$:
\begin{equation}
 \psi(\Delta\|\proj\mathbf u\|)\,
 \tanh\left(\frac{aR\Delta}{2\sigma^2}\right).
 \label{eq:product}
\end{equation}
This quantity is positive for unequal qualities and zero for a tie. Every assignment has positive conditional probability. Averaging over the remaining variables and summing over groups gives Eq.~\eqref{eq:expect}. A group contributes strictly along $\mathbf n$ in expectation exactly when its qualities vary. \hfill$\square$

\paragraph{Small quality differences.}
For fixed $R>0$, $S_{-c}$ and $\sigma$, both factors in Eq.~\eqref{eq:product} vanish linearly with $\Delta$. The derivative in Eq.~\eqref{eq:psi_derivative} is bounded by $1/R$, so we can differentiate under the expectation at zero. The resulting quadratic dependence is conditional on the score range. A small gap between distortion levels need not imply a small perceptual gap.

\subsection{Alignment and the probability of a correct ranking}
\label{app:alignment}
If $\rvec=\mathbf 0$, the scoring direction does not change. Otherwise Eq.~\eqref{eq:rotate} gives $\tan\theta=\|\rvec\|/(1+\beta)$. Since $\|\rvec\|\leq\|\mvec\|\leq1$ and $\beta\geq0$, the rotation is at most $\pi/4$. Writing $\vvec=\cos\theta\,\tvec+\sin\theta\,U(\rvec)$ gives
\begin{equation}
 \vvec^\top\mathbf u-a
 =\sin\theta\left[U(\rvec)^\top\mathbf u-a\tan(\theta/2)\right].
 \label{eq:angular_gain}
\end{equation}
Since $\sin\theta>0$, the term in brackets determines the sign in Eq.~\eqref{eq:alignment}. Even the best residual satisfies $U(\rvec)^\top\mathbf u\leq\|\proj\mathbf u\|=\sqrt{1-a^2}$. For $0<a<1$, improvement therefore requires $\theta<2\arccos a$. A better initial direction leaves less room to turn.

Consider a new within-group pair $x_i,x_j$ independent of the calibration images, with $\Delta=q_i-q_j>0$. For a unit direction $\mathbf w$ chosen independently of the pair, the projected difference is Gaussian with mean $\Delta\mathbf w^\top\mathbf u$ and variance $2\sigma^2$. Hence
\begin{equation}
 \Pr\!\left[\mathbf w^\top\fvec(x_i)>\mathbf w^\top\fvec(x_j)\mid\mathbf w\right]
 =\Phi\!\left(\frac{\Delta\mathbf w^\top\mathbf u}{\sqrt{2}\sigma}\right),
 \label{eq:pair_probability}
\end{equation}
where $\Phi$ is the standard normal cumulative distribution function. This probability increases strictly with alignment. For images from different groups, the projected difference also depends on their group offsets.

\subsection{Correlated feature variation}
\label{app:aniso}
Replace $\sigma^2\Id$ in Eq.~\eqref{eq:model} by a common covariance $\covmat$. Let $\nu=\tvec^\top\covmat\tvec>0$ be the score variance and $\mathbf k=\covmat\tvec/\nu$ the regression coefficient of the feature on its score. Gaussian regression gives $\mathbb E[\dvec\mid\mathbf s]=\delta\mathbf u+(R-a\delta)\mathbf k$. For equal qualities, this mean reduces to $R\mathbf k$, which need not be parallel to $\tvec$.

To isolate the effect of normalization, fix $S_0>0$. Since $\sum_c\dvec_c=S\mvec$ and $\|\mvec\|\leq1$,
\begin{equation}
 \left\|\mathbb E[\mvec]-\frac{\mathbb E[\sum_c\dvec_c]}{S_0}\right\|
 \leq \mathbb E\left[\left|1-S/S_0\right|\right].
 \label{eq:normalization_bound}
\end{equation}
The covariance direction describes the raw numerator exactly under equal qualities. The bound need not be small if the sum of feature distances varies substantially.

The bias can persist after normalization. Suppose quality is constant within each group and $\boldsymbol\epsilon_{ci}=z_{ci}\mathbf h$ for independent standard normal $z_{ci}$ and a unit vector $\mathbf h$ with $0<\tvec^\top\mathbf h<1$. The scores order images by $z_{ci}$, so each selected difference is a positive multiple of $\mathbf h$ almost surely. Thus $\mvec=\mathbf h$ and $\rvec=\proj\mathbf h\ne\mathbf 0$ despite equal quality.

\subsection{Exchanging partners after selection}
\label{app:partners}
Permuting the low-scoring images by $\pi$ preserves $\sum_c[\fvec(x_c^{\mathrm H})-\fvec(x_{\pi(c)}^{\mathrm L})]=S\mvec$ by reindexing. The sum of distances $S_\pi=\sum_c\|\fvec(x_c^{\mathrm H})-\fvec(x_{\pi(c)}^{\mathrm L})\|$ can change. For $S,S_\pi>0$, the new scoring direction is
\begin{equation}
 \vvec_\pi=U\left(\tvec+\frac{S}{S_\pi}\mvec\right)
 =U\left(\tvec+\frac{S\rvec}{S_\pi+\beta S}\right).
 \label{eq:scale}
\end{equation}
The rotation angle can change, but the residual retains its direction whenever it is nonzero. If either sum of distances vanishes, the common numerator is zero and both updates vanish.

\clearpage
\section{Implementation and Evaluation Protocols}
\label{app:protocol}
\paragraph{Encoders and image inputs.}
We use CLIP RN50 and ViT-L/14~\citep{radford2021clip}, OpenCLIP ViT-B/32 on LAION-400M~\citep{cherti2023scaling}, SigLIP B/16~\citep{zhai2023siglip}, SigLIP~2 B/16~\citep{siglip2}, PE-Core B/16~\citep{pecore}, EVA-02 B/16~\citep{eva02} and MobileCLIP2 S2~\citep{mobileclip2}, each with its own text encoder. We load the OpenAI weights with the \texttt{RN50} and \texttt{ViT-L-14} configurations of OpenCLIP 3.3.0. For LAION we use \texttt{ViT-B-32-quickgelu} at epoch $31$. We downsample with Lanczos filtering, split at integer midpoints with extra pixels on the right and bottom, and resize positional grids as needed.

\paragraph{Evaluation units.}
We fit no database-specific parameters. CSIQ~\citep{larson2010csiq} has $866$ distorted images of $30$ scenes and KADID-10k~\citep{lin2019kadid} has $10{,}125$ of $81$ scenes. We use $1{,}162$ photographs from LIVE Challenge~\citep{ghadiyaram2015database,ghadiyaram2016live}, $10{,}073$ from KonIQ-10k~\citep{hosu2020koniq} and $11{,}125$ from SPAQ~\citep{fang2020spaq}. We reverse difference scores when higher means worse and report raw correlations (Table~\ref{tab:full}).

\begin{figure}[!ht]
\centering
\begin{tikzpicture}[x=1pt,y=1pt,font=\footnotesize,inner sep=0pt]
\newcommand{\gaincell}[6]{%
 \fill[#3!#4] ({#1*39-19},{#2*14-6.5}) rectangle ({#1*39+19},{#2*14+6.5});
 \node[text=#5] at ({#1*39},{#2*14}) {$#6$};}
\newcommand{\interval}[4]{%
 \draw[ink,line width=1.05pt] ({313+365*#2},14*#1)--({313+365*#3},14*#1);
 \foreach \tail in {#2,#3}{\draw[ink] ({313+365*\tail},{14*#1-2})--({313+365*\tail},{14*#1+2});}
 \fill[pine] ({313+365*#4},14*#1) circle (2.3pt);
 \node[anchor=west] at (411,14*#1) {$\pgfmathprintnumber[fixed,precision=3,fixed zerofill]{#4}$};}
\foreach \idx/\name in {0/RN50,1/{ViT-L/14},2/OpenCLIP,3/SigLIP,4/SigLIP 2,5/PE-Core,6/EVA-02,7/Mobile}{
 \node at (39*\idx,85) {\name};}
\foreach \idx/\name in {5/CSIQ,4/KADID,3/LIVE-C,2/KonIQ,1/SPAQ,0/Mean}{
 \node[anchor=east] at (-23,14*\idx) {\name};}
\foreach \x/\val in {313/0,349.5/0.1,386/0.2}{
 \draw[black!20] (\x,-6)--(\x,76);
 \node at (\x,-14) {$\val$};}
\node[font=\small\bfseries] at (136,100) {Change in SRCC after calibration};
\node[font=\small\bfseries] at (373,100) {Mean gain and uncertainty};
\node at (373,85) {$95\%$ bootstrap intervals};
\input{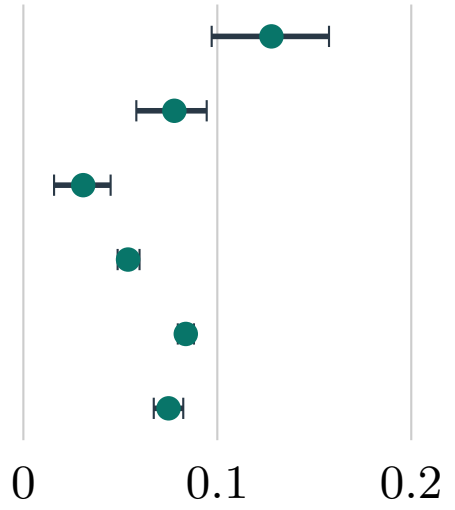}
\draw[ink,thin] (-19,7)--(292,7);
\end{tikzpicture}
\caption{\textbf{Calibration improves SRCC for $36$ of $40$ encoder--database pairs.}
Left: Spearman correlation with human ratings after calibration minus that of the initial text score on identical five-view features. Green marks gains, orange losses. Mobile denotes MobileCLIP2. Right: means across eight encoders with paired $95\%$ bootstrap intervals from resampling test scenes or photographs. The last row weights the five databases equally.}
\label{fig:gain}
\end{figure}

\paragraph{Uncertainty.}
We resample scenes on synthetic databases and photographs elsewhere, pairing methods on each draw. Fig.~\ref{fig:gain} uses $1{,}000$ draws with the same indices for all encoders. The random-sign control averages eight independent sign assignments. All intervals give the central $95\%$ conditional on the calibration data, encoders and evaluation databases.

\begin{table}[ht]
\centering
\tableformat
\caption{Five-view SRCC\,/\,PLCC~($\uparrow$) before and after calibration on TID2013~\citep{ponomarenko2015tid}. Gain is the calibrated score minus the initial score, computed before rounding. Shading marks the mean gain across the five databases.}
\label{tab:full}
\small
\begin{tabular*}{\linewidth}{@{\extracolsep{\fill}}llcccccc@{}}
\toprule
\multirow{2}{*}{Encoder} & \multirow{2}{*}{Score} & \multicolumn{2}{c}{Synthetic distortions} &
\multicolumn{3}{c}{Authentic distortions} & \multirow{2}{*}{Mean}\\
\cmidrule(lr){3-4}\cmidrule(lr){5-7}
 & & CSIQ & KADID & LIVE-C & KonIQ & SPAQ & \\\midrule
\tableinput tab-encoder_changes.tex
\bottomrule
\end{tabular*}
\end{table}

\paragraph{Five-database comparisons.}
With $3{,}000$ paired draws and equal database weights, ViT-L/14 gains $0.019$ in mean SRCC ($[0.011,0.028]$) over its initial score and $0.006$ ($[-0.008,0.022]$) over Q-Debias. The latter difference changes sign if we omit either synthetic database. The PLCC gains are $0.026$ ($[0.018,0.035]$) and $0.027$ ($[0.013,0.042]$), respectively.

\clearpage

\paragraph{IQA prompts and image selection.}
All eight encoders use the same $16$ prompt pairs (Table~\ref{tab:prompt_families}). Each pair contributes one unit direction to Eq.~\eqref{eq:text}. If several images tie for the highest or lowest score in Eq.~\eqref{eq:endpoints}, we select the first in input order. We use the categories only to sample subsets. Appendix~\ref{app:grouping} tests the same grouping rules with three public prompt pools.

\begin{table}[!ht]
\centering
\tableformat
\caption{The $16$ IQA prompt pairs. In each category, the filled circle~($\bullet$) marks the pair in the four-pair subset. The eight-pair subset also includes the pair marked with an open circle~($\circ$). The model encodes each phrase separately.}
\label{tab:prompt_families}
\footnotesize
\setlength{\tabcolsep}{3pt}
\renewcommand{\arraystretch}{1.07}
\newcommand{\promptgroup}[1]{\multicolumn{3}{@{}>{\columncolor{tablegray}[0pt][0pt]}l@{}}{\hspace{.35em}\textbf{#1}}}
\begin{tabular*}{\linewidth}{@{\extracolsep{\fill}}c@{\hspace{2pt}}ll@{\hspace{1.5em}}c@{\hspace{2pt}}ll@{}}
\toprule
& Positive prompt & Negative prompt & & Positive prompt & Negative prompt\\
\midrule
\tableinput tab-prompt_families.tex
\bottomrule
\end{tabular*}
\end{table}

\paragraph{Sensitivity to the number of prompts.}
We shuffle the $16$ pairs once and take the first one or two per category (Table~\ref{tab:prompt_families}). For $32$ pairs, we expand each category to eight, keeping all $16$ original pairs. All encoders use the same sets. For each set, we recompute the text direction and reselect both endpoints in each group.

\clearpage
\begin{figure}[!ht]
\centering
\begin{tikzpicture}[x=1pt,y=1pt,font=\small]
\pgfplotsset{bankpanel/.style={
  chart,scale only axis,width=176pt,height=89pt,anchor=south west,
  xmin=.7,xmax=4.3,
  xtick={1,2,3,4},xticklabels={$4$,$8$,$16$,$32$},
  ymin=.425,ymax=.835,ytick={.5,.6,.7,.8},ymajorgrids,
  xlabel={Number of prompt pairs},xlabel style={font=\small},
  title style={font=\small\bfseries,yshift=-2pt},
  yticklabel style={/pgf/number format/fixed,/pgf/number format/precision=1},
  every axis plot/.append style={line width=1.1pt,mark size=2.3pt},
  nodes near coords={$\pgfmathprintnumber[fixed,fixed zerofill,precision=3]{\pgfplotspointmeta}$},
  every node near coord/.append style={font=\footnotesize,fill=white,inner sep=1pt,outer sep=3pt}}}
\begin{axis}[bankpanel,at={(0pt,0)},title={Mean SRCC}]
  \addplot[blueaxis,dashed,mark=square*,mark options={solid,fill=white},nodes near coords style={below,yshift=-.8pt}]
    coordinates {(1,0.5310954) (2,0.5861103) (3,0.6709926) (4,0.6400920)};
  \addplot[pine,mark=*,nodes near coords style={above,yshift=.8pt}]
    coordinates {(1,0.7077661) (2,0.7230703) (3,0.7458535) (4,0.7370211)};
\end{axis}
\begin{axis}[bankpanel,at={(224pt,0)},title={Mean PLCC}]
  \addplot[blueaxis,dashed,mark=square*,mark options={solid,fill=white},nodes near coords style={below,yshift=-.8pt}]
    coordinates {(1,0.5338381) (2,0.5894122) (3,0.6779270) (4,0.6438654)};
  \addplot[pine,mark=*,nodes near coords style={above,yshift=.8pt}]
    coordinates {(1,0.7192142) (2,0.7360766) (3,0.7621152) (4,0.7510873)};
\end{axis}
\draw[blueaxis,line width=1.1pt,dashed] (91,118)--(113,118);
\draw[blueaxis,fill=white,line width=1pt] (99.8,115.8) rectangle (104.2,120.2);
\node[anchor=west] at (116,118) {Initial text score};
\draw[pine,line width=1.1pt] (221,118)--(243,118);
\fill[pine] (232,118) circle (2.5pt);
\node[anchor=west] at (246,118) {After calibration};
\end{tikzpicture}
\caption{\textbf{Calibration narrows the performance gap between prompt sets.} Each point averages eight encoders and five databases. The $4$- and $8$-pair subsets contain one and two pairs per category, respectively. The $32$-pair set expands each category to eight pairs.}
\label{fig:bank}
\end{figure}
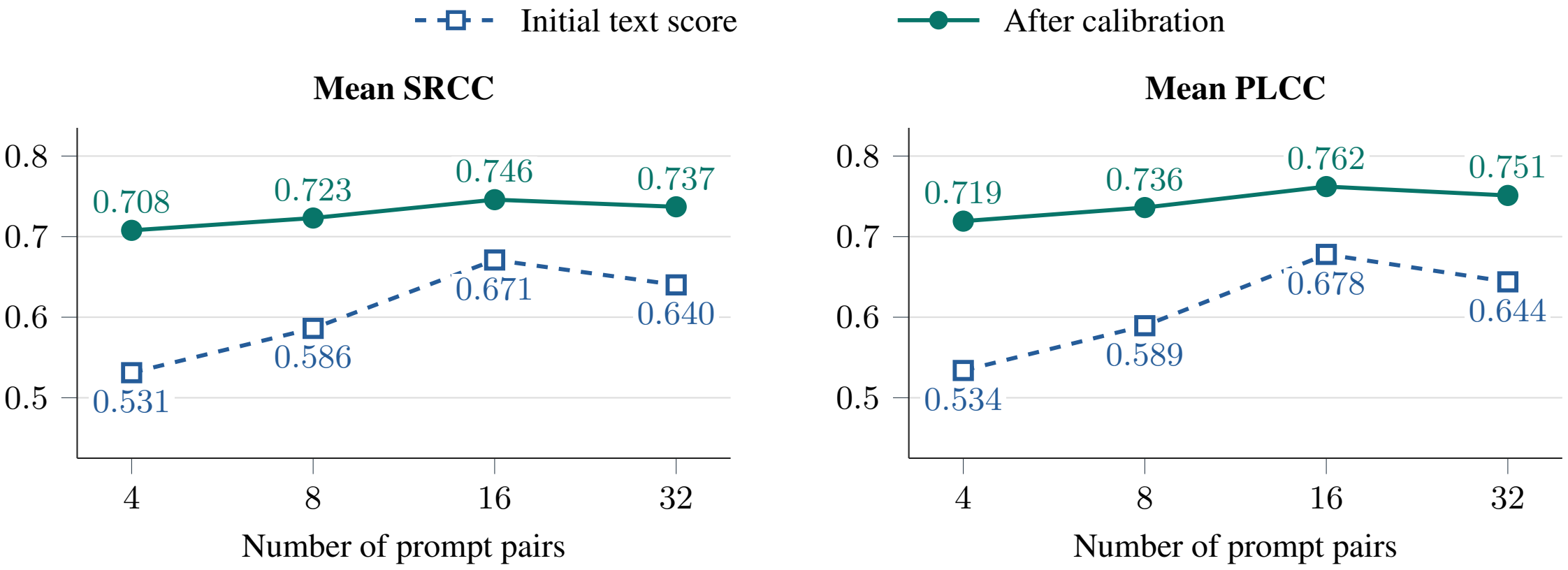

With either one or two pairs per category, calibration improves SRCC in all $40$ encoder--database combinations. The default $16$ pairs yield the highest mean SRCC and PLCC (Fig.~\ref{fig:bank}). Since we test one set per size, the differences reflect both the number of pairs and their wording.

\paragraph{External baselines.}
Both QDA and \SCtwo{} select examples within a scene before testing (Table~\ref{tab:cues}). QDA ranks versions by similarity to a pristine reference. \SCtwo{} also holds the distortion type constant and ranks versions by its own text score. Table~\ref{tab:selection} separates the effects of grouping and ordering.

For CLIP-IQA~\citep{wang2023clipiqa}, we use the single contrast \emph{good/bad} and one view, with no visual positional embedding for RN50. MA-CLIP~\citep{maclip} scores the full image and sliding-window crops. We implement dipIQ, ranking-only RankIQA, ZEN-IQA and Q-Debias, using mPLUG-Owl3~\citep{ye2025owl} for the latter. We use ImageGAN for RecycleD, synthetic DUBMA and the released QualiCLIP weights. HIFC-IQA filters $3{,}000$ CLIP-scored TID2013 images using unlabeled test features.

\begin{table}[!ht]
\centering
\tableformat
\caption{Frozen vision--language models for IQA without human ratings. Offline selection identifies the high- and low-scoring examples that define QDA's prototypes or the \SCtwo{} update. Q-Debias creates degraded copies of each test image. HIFC-IQA uses other test images to filter its gallery for retrieval.}
\label{tab:cues}
\small
\newcommand{\yescue}{\ensuremath{\checkmark}}
\newcommand{\nocue}{\textcolor{black!38}{--}}
\setlength{\tabcolsep}{0pt}
\begin{tabular}{w{l}{.234\linewidth}w{l}{.192\linewidth}w{c}{.170\linewidth}w{c}{.161\linewidth}w{c}{.131\linewidth}w{c}{.112\linewidth}}
\toprule
\multirow{2}{*}{Method} & \multirow{2}{*}{Scoring mechanism} &
\multicolumn{2}{c}{Offline sample selection} & \multicolumn{2}{c}{Test-time requirements}\\
\cmidrule(lr){3-4}\cmidrule(l){5-6}
& & Grouped by & Ranking cue & Degraded copies & Other images\\
\midrule
CLIP-IQA~\citep{wang2023clipiqa} & Prompt similarity & \nocue & \nocue & \nocue & \nocue\\
ZEN-IQA~\citep{miyata2024zeniqa} & Attribute aggregation & \nocue & \nocue & \nocue & \nocue\\
MA-CLIP~\citep{maclip} & Magnitude-aware fusion & \nocue & \nocue & \nocue & \nocue\\
Q-Debias~\citep{chen2026qdebias} & Conditional prediction & \nocue & \nocue & \yescue & \nocue\\
HIFC-IQA~\citep{hifciqa} & Retrieval and fusion & \nocue & \nocue & \nocue & \yescue\\
QDA~\citep{signal} & Feature amplification & Scene & Reference similarity & \nocue & \nocue\\
\rowcolor{tablegray}
\textbf{\SCtwo{} (ours)} & Direction calibration & Scene, distortion type & \textbf{Own predictions} & \nocue & \nocue\\
\bottomrule
\end{tabular}
\end{table}

\paragraph{Original QDA.}
Table~\ref{tab:external} uses the released RN50 prototypes and ViT-L/14 prototypes from the authors' code~\citep{signal}. For ViT-L/14, QDA selects the $50$ nearest and $50$ farthest versions by cosine similarity to each original, including the original in the high set. Only ViT-L/14 retains positional embeddings. Table~\ref{tab:prototypes} excludes originals from both sets.

\paragraph{SPAQ inputs.}
Statistical models use the original images. MA-CLIP uses $448\times448$ inputs and sliding windows. QDA and \SCtwo{} cap the short side at $448$ pixels. Other neural models start with a $512$-pixel short side.

\clearpage
\section{Parameter Sensitivity and Computational Cost}
\label{app:controls}
\paragraph{Calibration and test views.}
Does calibration still help without quadrants? With full images alone, \SCtwo{} gains nearly as much in mean SRCC as with five views (Table~\ref{tab:views}c). Adding quadrants matters more at test time than during calibration. Even with fixed KADIS prototypes, QDA benefits from averaging the full image and quadrant embeddings on ViT-L/14, but not on RN50 (Table~\ref{tab:views}a). We use five views at both stages of \SCtwo{} to keep the image representation consistent.

\begin{table}[ht]
\centering
\tableformat
\caption{Mean SRCC\,/\,PLCC ($\uparrow$) on five databases. (a) Two CLIP encoders. (b,c) Averages over eight encoders. Gains in (c) are relative to the initial score with the same test input. We compute gains and identify the best correlations (bold) before rounding, comparing methods in (a) and settings within each row in (b,c). Gray marks the default weights.}
\label{tab:views}
\small
\begin{tabular*}{\linewidth}{@{\extracolsep{\fill}}lccccc@{}}
\toprule
\multirow{2}{*}{(a) Method} & \multirow{2}{*}{Calibration views} &
\multicolumn{2}{c}{RN50~\citep{radford2021clip}} & \multicolumn{2}{c}{ViT-L/14~\citep{radford2021clip}}\\
\cmidrule(lr){3-4}\cmidrule(lr){5-6}
& & Full image & Five views & Full image & Five views\\\midrule
\tableinput tab-view_count.tex
\midrule
\end{tabular*}\par
\begin{tabular*}{\linewidth}{@{\extracolsep{\fill}}lccc>{\columncolor{tablegray}}cc@{}}
(b) Calibration view weights & Equal per scale & Equal per scale & Equal per view & Equal per view & Equal per view\\
Test view weights & Equal per scale & Equal per view & Equal per view & Equal per view & Equal per view\\
Aggregation & Distance-weighted & Distance-weighted & Uniform & Distance-weighted & Distance-weighted\\
Calibration coefficient $\lambda$ & $1$ & $1$ & $1$ & $1$ & $0.5$\\\midrule
\tableinput tab-views.tex
\midrule
\end{tabular*}\par
\begin{tabular*}{\linewidth}{@{\extracolsep{\fill}}lccccc@{}}
\multirow{2}{*}{(c) Test input} & \multirow{2}{*}{Initial} &
\multicolumn{2}{c}{\SCtwo{} calibrated on full images} &
\multicolumn{2}{c}{\SCtwo{} calibrated on five views}\\
\cmidrule(lr){3-4}\cmidrule(lr){5-6}
& & SRCC\,/\,PLCC & Gain & SRCC\,/\,PLCC & Gain\\\midrule
\tableinput tab-calibration_views.tex
\bottomrule
\end{tabular*}
\end{table}

\paragraph{View and group weights.}
Equal weights per scale assign $1/2$ to the full image and $1/8$ to each quadrant. Equal weights per view assign $1/5$ to each view. With equal view weights and $\lambda=1$, weighting $U(\dvec_c)$ by feature distance $\|\dvec_c\|$ (Eq.~\eqref{eq:mean}) raises mean SRCC by only $0.001$ over uniform averaging.

\paragraph{Calibration coefficient.}
In $U(\tvec+\lambda\mvec)$, the coefficient $\lambda\geq0$ sets the update norm to $h=\lambda\|\mvec\|$ (Appendix~\ref{app:normalization}). At $\lambda=0.5$, both correlations improve over text in all $40$ tests. At $\lambda=1$, SRCC improves in $36$ and PLCC in $37$, but their means are higher ($0.746/0.762$ vs.\ $0.741/0.754$).

\paragraph{Cost.}
We calibrate once on $15{,}000$ views. Each score needs five encodings and one dot product. After $50$ warm-ups, we time three passes over $500$ decoded images, synchronizing CUDA per image. We use two PyTorch threads on an AMD EPYC 7K62 and an RTX 5880 Ada. For these timings, \SCtwo{} uses FP16 from encoding through scoring. Peak memory is \timing{memRN50} MiB for RN50 and \timing{memViT-L-14} MiB for ViT-L/14.

\begin{table}[ht]
\centering
\tableformat
\caption{Throughput on LIVE Challenge~\citep{ghadiyaram2016live}. FPS includes preprocessing, transfers and scoring but excludes loading and calibration. Baselines use default precision. QDA uses full images and \SCtwo{} uses five views. \timing{pending}}
\label{tab:fps}
\small
\begin{tabular*}{\linewidth}{@{\extracolsep{\fill}}lcr!{\hspace{7pt}\color{black!35}\vrule width .35pt\hspace{7pt}}lcr@{}}
\toprule
Method & Device & FPS $\uparrow$ & Method & Device & FPS $\uparrow$\\\midrule
NIQE~\citep{mittal2013niqe} & CPU & \timing{niqe} & MA-CLIP~\citep{maclip} & GPU & \timing{maclip} \\
IL-NIQE~\citep{zhang2015ilniqe} & CPU & \timing{ilniqe} & ZEN-IQA~\citep{miyata2024zeniqa} & GPU & \timing{zeniqa_port} \\
MDFS~\citep{ni2024mdfs} & CPU & \timing{mdfs} & Q-Debias~\citep{chen2026qdebias} & GPU & \timing{qdebias} \\
dipIQ~\citep{ma2017dipiq} & GPU & \timing{dipiq_port} & HIFC-IQA~\citep{hifciqa} & GPU & \timing{hifc} \\
RankIQA~\citep{liu2017rankiqa} & GPU & \timing{rankiqa} & QDA (RN50)~\citep{signal} & GPU & \timing{qda_RN50} \\
RecycleD~\citep{zhu2021recycled} & GPU & \timing{recycled} & QDA (ViT-L/14)~\citep{signal} & GPU & \timing{qda_ViT-L-14} \\
DUBMA~\citep{wang2025dubma} & GPU & \timing{dubma} & \textbf{\SCtwo{} (RN50)} & GPU & \timing{ours_RN50} \\
QualiCLIP~\citep{agnolucci2025qualiclip} & GPU & \timing{qualiclip} & \textbf{\SCtwo{} (ViT-L/14)} & GPU & \timing{ours_ViT-L-14} \\
CLIP-IQA~\citep{wang2023clipiqa} & GPU & \timing{clipiqa} &  & &  \\
\bottomrule
\end{tabular*}
\end{table}

\clearpage
\section{Ranking Reversals on KADID-10k}
\label{app:reversals}
Each of the $81$ scenes has five versions under each of $25$ distortion types. We exclude $209$ of $20{,}250$ pairs with equal mean opinion scores. No model scores tie on the remaining pairs. For each pair, $\Delta\fvec$ denotes the feature of the higher-rated image minus that of the lower-rated one. We use ratings only for evaluation.

\begin{figure}[!ht]
\centering
\includegraphics[width=\linewidth]{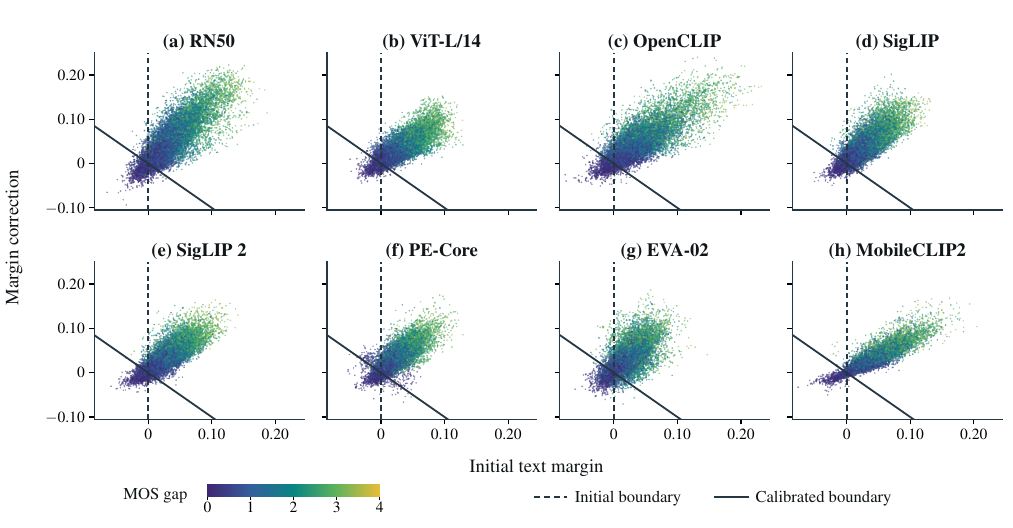}
\caption{\textbf{Orthogonal directions can give correlated scores.} Each point represents one KADID-10k pair. We plot the initial margin $\tvec^\top\Delta\fvec$ against the margin correction $\rvec^\top\Delta\fvec/(1+\beta)$ (Eq.~\eqref{eq:rotate}). The initial order agrees with viewers to the right of the dashed line, the calibrated order above the solid line. Color denotes the absolute gap in mean opinion scores (MOS).}
\label{fig:planes}
\end{figure}

For Fig.~\ref{fig:ranking}a, we divide pairs into fifths by absolute text score gap for each encoder. Within the closest fifth we form five bins by absolute MOS gap, keeping ties together (Fig.~\ref{fig:ranking}b). We resample the $81$ scenes with replacement $4{,}000$ times, holding bins fixed and using the same draws across encoders and directions. The $95\%$ intervals use the $2.5$th and $97.5$th percentiles of the resulting means or paired differences.

\begin{figure}[!ht]
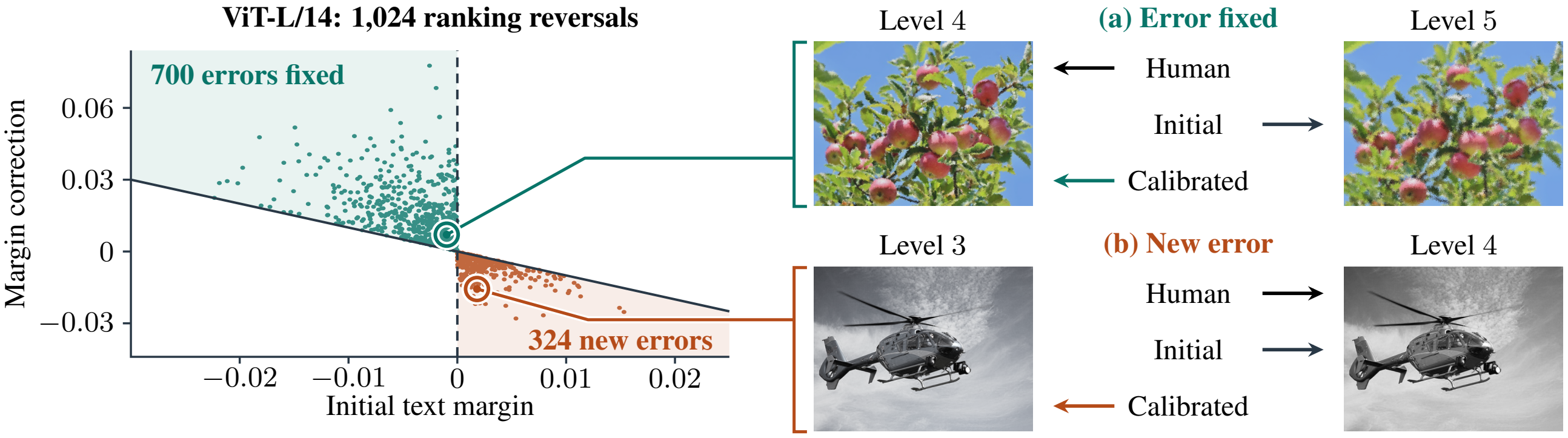

\centering
\input{fig-pair_points}
\begin{tikzpicture}[x=1pt,y=1pt,inner sep=0pt,font=\footnotesize,
  heading/.style={font=\small\bfseries},
  lead/.style={line width=.95pt,line join=round,preaction={draw=white,line width=2.2pt}},
  seg/.style={line width=.65pt,ink}]
\path[use as bounding box] (0,0) rectangle (486,133);
\node[heading] at (133,128) {ViT-L/14: \reversalCount{} ranking reversals};
\begin{scope}[xshift=5pt,yshift=3pt,yscale=.845]
\fill[pine!9] (35,89.12)--(136.4,62.72)--(136.4,136.64)--(35,136.64)--cycle;
\fill[rust!10] (136.4,62.72)--(220.9,40.72)--(220.9,24)--(136.4,24)--cycle;
\draw[seg] (35,136.64)--(35,24)--(220.9,24);
\foreach \i/\lab in {-20/-0.02,-10/-0.01,0/0,10/0.01,20/0.02}{
 \draw[seg] ({136.4+3.38*\i},24)--++(0,-2.5);
 \node at ({136.4+3.38*\i},16) {$\lab$};}
\foreach \i/\lab in {-30/-0.03,0/0,30/0.03,60/0.06}{
 \draw[seg] (35,{62.72+.88*\i})--++(-2.5,0);
 \node[anchor=east] at (30,{62.72+.88*\i}) {$\lab$};}
\node[font=\small] at (128,5) {Initial text margin};
\node[font=\small,rotate=90] at (-.2,80.32) {Margin correction};
\plotReversals
\draw[ink,line width=.75pt] (35,89.12)--(220.9,40.72);
\draw[ink,line width=.75pt,dash pattern=on 3pt off 2pt] (136.4,24)--(136.4,136.64);
\end{scope}
\node[anchor=west,pine,fill=pine!9,inner sep=1pt,font=\footnotesize\bfseries] at (45,111) {\fixedCount{} errors fixed};
\node[anchor=east,rust,fill=rust!10,inner sep=1pt,font=\footnotesize\bfseries] at (222,28.6) {\newErrorCount{} new errors};
\draw[lead,pine] (fix)--(181,85)--(246,85);
\draw[lead,rust] (err)--(182,34.8)--(246,34.8);
\foreach \p/\col in {fix/pine,err/rust}{
 \draw[white,line width=2.6pt] (\p) circle[radius=3.55pt];
 \draw[\col,line width=1.12pt] (\p) circle[radius=3.55pt];
 \fill[\col] (\p) circle[radius=1.22pt];}
\foreach \dy/\tone/\aa/\bb/\leftlevel/\rightlevel/\human/\what in {
 70/pine/I03_19_04/I03_19_05/4/5/-1/{(a) Error fixed},
 0/rust/I01_07_03/I01_07_04/3/4/1/{(b) New error}}{
 \begin{scope}[shift={(0,\dy)}]
 \draw[\tone,line width=.95pt] (250,51)--(246,51)--(246,0)--(250,0);
 \node[anchor=south west] at (252,0) {\includegraphics[width=68pt]{fig-\aa.png}};
 \node[anchor=south east] at (485,0) {\includegraphics[width=68pt]{fig-\bb.png}};
 \node at (286,58) {Level $\leftlevel$};
 \node at (451,58) {Level $\rightlevel$};
 \node[heading,\tone] at (368.5,58) {\what};
 \foreach \y/\who/\side/\colorname in {43/Human/\human/black,25.5/Initial/1/ink,8/Calibrated/-1/\tone}{
  \node[font=\small] at (368.5,\y) {\who};
  \draw[\colorname,line width=1.08pt,-{Stealth[length=4.8pt,width=4.4pt]}]
    ({368.5+23*\side},\y)--({368.5+42*\side},\y);}
 \end{scope}}
\end{tikzpicture}
\caption{\textbf{Calibration corrects more errors than it introduces.} Each point is a KADID-10k pair whose order reverses in Fig.~\ref{fig:planes}b. Arrows point to the image with the higher MOS or model score. Calibration favors the milder distortion in both examples, but viewers prefer it only in (a).}
\label{fig:detail}
\end{figure}

\paragraph{Does the restriction to close scores matter?}
On the $20{,}041$ KADID-10k pairs in Fig.~\ref{fig:ranking}a, accuracy averages $87.81\%$ for $\tvec$, $89.97\%$ for $\mvec$, $89.64\%$ for $\rvec$ and $90.38\%$ for $\vvec$. The loss from replacing $\mvec$ with $\rvec$ is $0.32$ percentage points $[0.27,0.37]$ overall and $0.41$ $[0.25,0.57]$ on close pairs. In both tests the initial text score still selects the calibration images.

\clearpage
\section{Image Grouping and Calibration Efficiency}
\label{app:promptcov}
\subsection{Do severity coverage and prompt choice explain the grouping effect?}
\label{app:grouping}
In Table~\ref{tab:bygroup}a, only $3.8\%$ of the groups sharing just a distortion type cover all five levels. We repartition TID2013~\citep{ponomarenko2015tid} into $600$ groups of five, using each image once. Levels constrain the groups in Table~\ref{tab:bygroup}b but never select the endpoints. The advantage of grouping by scene persists across all three public prompt pools (Table~\ref{tab:publicgroups}).

\begin{table}[!ht]
\centering
\tableformat
\caption{Grouping with Table~\ref{tab:prompt_families} prompts. Sharing one factor requires five distinct values of the other. Bold marks the best SRCC\,/\,PLCC ($\uparrow$) in each column per panel. We average over eight encoders and $20$ draws for randomized groups.}
\label{tab:bygroup}
\small
\begin{tabular*}{\linewidth}{@{\extracolsep{\fill}}lccccc!{\hspace{3pt}}c@{}}
\iqsplit{Calibration groups}
\rowcolor{tablegray}\multicolumn{7}{l}{\textbf{(a) No level constraint}}\\
\tableinput tab-group.tex
\rowcolor{tablegray}\multicolumn{7}{l}{\textbf{(b) One image per level}}\\
\tableinput tab-group_levels.tex
\bottomrule
\end{tabular*}
\end{table}

\begin{table}[!ht]
\centering
\tableformat
\caption{Grouping without level constraints. We recompute $\tvec$ and reselect endpoints for \emph{Good photo.} and \emph{Bad photo.}~\citep{wang2023clipiqa}, \href{https://github.com/chaofengc/IQA-PyTorch/blob/main/pyiqa/archs/clipiqa_arch.py}{PyIQA} and \href{https://github.com/Lightning-AI/torchmetrics/blob/v1.7.4/src/torchmetrics/functional/multimodal/clip_iqa.py}{TorchMetrics v1.7.4}. Bold marks the best mean SRCC\,/\,PLCC ($\uparrow$) over eight encoders and five databases per row.}
\label{tab:publicgroups}
\small
\begin{tabular*}{\linewidth}{@{\extracolsep{\fill}}lccccc@{}}
\toprule
Prompt pairs & Initial & Random & Distortion type only & Scene only & Scene and type\\\midrule
\tableinput tab-public_groups.tex
\bottomrule
\end{tabular*}
\end{table}

\subsection{How many calibration scenes are needed?}
\label{app:scenes}
\begin{figure}[!ht]
\centering
\includegraphics[width=.80\linewidth]{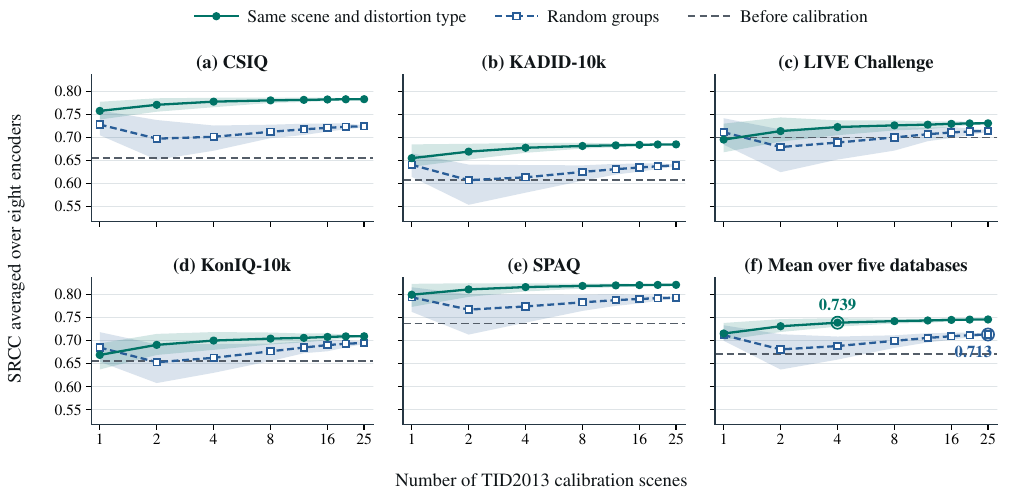}
\caption{We draw $100$ orders of the $25$ scenes, each first four times. Each prefix keeps all types and levels, grouped by scene and type or shuffled into sets of five. Curves average eight encoders and all draws. Bands cover the middle $90\%$ of draws.}
\label{fig:budgetcurves}
\end{figure}

\clearpage
\begin{table}[!ht]
\centering
\tableformat
\caption{SRCC\,/\,PLCC ($\uparrow$) before calibration and with four or all $25$ scenes, averaged over eight encoders and $100$ draws. Bold marks the best result per row and metric. The four-scene comparison uses $16\%$ of the calibration images.}
\label{tab:scene_counts}
\small
\begin{tabular*}{\linewidth}{@{\extracolsep{\fill}}lccccc@{}}
\toprule
& &\multicolumn{2}{c}{Four scenes ($480$ images)} &\multicolumn{2}{c}{All $25$ scenes ($3{,}000$ images)}\\
\cmidrule(lr){3-4}\cmidrule(lr){5-6}
Test database & Initial & Random & Scene and distortion type & Random & Scene and distortion type\\
\midrule
\tableinput tab-scene_counts.tex
\bottomrule
\end{tabular*}
\end{table}

\paragraph{Four scenes versus all scenes.}
Four scenes grouped by scene and type beat all $25$ grouped randomly in mean SRCC on each database (Table~\ref{tab:scene_counts}). The difference averaged over all encoders and tests is positive in every draw, with the middle $90\%$ between $0.017$ and $0.036$. Individual encoders need not follow the mean. For ViT-L/14, the corresponding five-database averages are $0.787$ and $0.790$.

Four scenes retain $90.7\%$ of the full mean SRCC gain. With all $25$ scenes, random grouping gives $0.714$ for the first $20$ draws (Table~\ref{tab:groups}) and $0.713$ for all $100$ (Fig.~\ref{fig:budgetcurves}).

\subsection{Do we need all ten pairs in a group?}
\label{sec:pairbudget}
We sample groups, not scenes. Both rules score all five images in each group (Fig.~\ref{fig:pairbudget}a). \SCtwo{} needs only the identities of the highest- and lowest-scoring images to form the update from their features. The covariance rule weights all ten differences $\dvec_{cij}=\fvec(x_{cj})-\fvec(x_{ci})$ by their signed score gaps $\Delta T_{cij}=\tvec^\top\dvec_{cij}$ and replaces $\mvec$ in Eq.~\eqref{eq:predict} with
\begin{equation}
 \mvec_{\mathrm{cov}}=
 \frac{\sum_{c,i<j}\Delta T_{cij}\,\dvec_{cij}}
      {\sum_{c,i<j}|\Delta T_{cij}|\,\|\dvec_{cij}\|}.
 \label{eq:covariance}
\end{equation}
The numerator is $25C\,\mathbf W\tvec$ for the pooled within-group covariance $\mathbf W$ (divisor $5C$). Each rule sets its own angle.

\input{fig-group_budget}

\begin{table}[!ht]
\centering
\tableformat
\caption{Mean SRCC\,/\,PLCC ($\uparrow$) on the same TID2013 groups, starting from $0.671\,/\,0.678$. We test each group alone, sample $600$ subsets per intermediate size without replacement within each draw, and use all $600$ groups once.}
\label{tab:withincov}
\small
\setlength{\tabcolsep}{3.45pt}
\begin{tabular}{lcccccccc}
\toprule
\multirow{2}{*}{Update} & \multirow{2}{*}{\shortstack{Pairs per\\group}} & \multirow{2}{*}{\shortstack{Use of\\scores}} & \multicolumn{6}{c}{Number of calibration groups}\\
\cmidrule(lr){4-9}
& & & $1$ & $2$ & $4$ & $8$ & $32$ & $600$\\\midrule
\tableinput tab-within_covariance.tex
\bottomrule
\end{tabular}
\end{table}

Covariance leads with one or two groups (Table~\ref{tab:withincov}). With one group, both trail the initial score. One nonzero difference gives $\|\mvec\|=1$, but ten can partly cancel. From four groups on, the methods differ by less than $0.002$ on both metrics.

\clearpage
\section{Selection versus Pairing}
\label{app:pair}
\subsection{Swapping partners before selection}
\paragraph{Two-image intervention.}
Each run includes $25$ pairs for each of $24$ distortion types. For each gap $g\in\{1,2,3,4\}$ in distortion levels, we randomly assign starting levels $1,\ldots,5-g$ to the types in equal proportions. Within each type, we cyclically permute a random subset of the more distorted images, replacing $0$, $150$, $300$, $450$ or $600$ partners in total. We use the same permutation order across gaps and average over ten runs. At a given gap, swapping preserves the two sets of images at the lower and higher distortion levels but can change which images the text score favors. The images can differ across gaps, and swapping can change the dependence between pairs. Let $\mathcal L_g$ denote the SRCC for same-scene pairs minus the SRCC after swapping all partners at gap $g$. We compute $\mathcal L_1-\mathcal L_4$ from unrounded correlations.

\begin{table}[ht]
\centering
\tableformat
\caption{Sensitivity of \SCtwo{} to cross-scene swaps. Each entry gives the SRCC loss at adjacent levels minus the loss at the extremes ($\mathcal L_1-\mathcal L_4$), averaged over ten runs. Positive values mean that swapping hurts more or helps less at adjacent levels.}
\label{tab:inter}
\small
\begin{tabular*}{\linewidth}{@{\extracolsep{\fill}}lccccc!{\hspace{3pt}}c@{}}
\iqsplit{Encoder}
\tableinput tab-swap_contrast.tex
\bottomrule
\end{tabular*}
\end{table}

\paragraph{A scoring rule that discards pair identities.}
We apply the scoring rule of QDA~\citep{signal} to the five-view features and prompts of \SCtwo{}. The text score selects the high and low examples in Eq.~\eqref{eq:endpoints}. Denote their mean features by $\boldsymbol\mu_+$ and $\boldsymbol\mu_-$, respectively. Stack the two unit prototypes $U(\boldsymbol\mu_\pm)^\top$ as rows of $\mathbf A$, positive first. Their raw means define the direction $\mathbf a=U(\boldsymbol\mu_+-\boldsymbol\mu_-)$. For each sign, let $\mathbf u_\pm$ be the normalized mean of the $N$ text embeddings $\mathbf e(p_j^\pm)$. QDA adjusts each text vector by a softmax over the two prototypes and amplifies the image feature along $\mathbf a$:
\begin{equation}
 \mathbf q_\pm=U\!\left(\mathbf u_\pm+2\mathbf A^\top
 \operatorname{softmax}(2\mathbf A\mathbf u_\pm)\right),\qquad
 Q_{\text{\QDASC}}(x)= U(\mathbf q_+-\mathbf q_-)^\top
 U\!\left(\fvec(x)+2(\mathbf a^\top\fvec(x))\mathbf a\right).
 \label{eq:qda_scoring}
\end{equation}
The outer $U$ on the image side normalizes the amplified feature, since $\fvec(x)$ need not have unit norm. \QDASC{} retains no pair identities. With two images per group, $\boldsymbol\mu_\pm$ equal the overall feature mean plus or minus $S\mvec/(2C)$. With five, selection also determines which three images per group are discarded.

\begin{table}[ht]
\centering
\tableformat
\caption{Cross-scene swaps within each TID2013 distortion type before selection. Gaps $1$ and $4$ denote adjacent and extreme levels. We average SRCC\,/\,PLCC ($\uparrow$) over ten runs, eight encoders and five databases and compute losses before rounding.}
\label{tab:gap}
\begin{tabular*}{\linewidth}{@{\extracolsep{\fill}}lccc>{\columncolor{tablegray}}c@{}}
\toprule
Scoring rule & Level gap & Same scene & Swapped scenes & SRCC / PLCC loss\\\midrule
\tableinput tab-gap_scores.tex
\bottomrule
\end{tabular*}
\end{table}

\paragraph{Changing the scoring rule.}
The contrast is positive in all $40$ settings for \SCtwo{} and $39$ for \QDASC{} (Tables~\ref{tab:inter} and~\ref{tab:gap}). On KonIQ-10k with ViT-L/14, swapping raises SRCC at both gaps for both rules. The gain is larger at the extremes for \SCtwo{} but larger at adjacent levels for \QDASC{}.

\clearpage
\subsection{Swapping partners after selection}
In Table~\ref{tab:gap}, we exchange the more distorted images before the model chooses a winner. In Table~\ref{tab:stage}, we start with the same pairs but exchange the images that lost according to $T$, regardless of severity. We use the same random cycle within each distortion type. The middle column keeps each original winner. The last column chooses the higher-scoring image in each new pair without changing any individual score.

% Same SigLIP example as in the comparison-partner figure.
\begin{table}[!ht]
\centering
\tableformat
\setlength{\tabcolsep}{3pt}
\definecolor{flipred}{HTML}{942F36}
\caption{Swapping the lower-ranked images across scenes after selection. In the SigLIP example from Fig.~\ref{fig:grid}a, we exchange the two images on the right and keep the original winners (boxed). Reranking makes the blurrier island beat the sharper wall (red arrow). Gaps $g=1$ and $g=4$ compare adjacent and extreme distortion levels. Bold marks the best mean SRCC~($\uparrow$) per row over ten runs, eight encoders and five databases.}
\label{tab:stage}
% The left image is always level 1, the right image level 2. The last
% argument is the assigned winner, not necessarily the higher text score.
\newcommand{\showpair}[3]{%
  \begin{tikzpicture}[x=1pt,y=1pt,inner sep=0pt,outer sep=0pt,baseline=-2.2pt]
    \path[use as bounding box] (-56,-21.5) rectangle (56,21.5);
    \node (leftpic) at (-32,0) {\includegraphics[width=45pt]{fig-t#1-1.png}};
    \node (rightpic) at (32,0) {\includegraphics[width=45pt]{fig-t#2-2.png}};
    \draw[pine,line width=1.15pt]
       ([shift={(-1pt,-1pt)}]#3pic.south west) rectangle
       ([shift={(1pt,1pt)}]#3pic.north east);
    \def\winner{#3}\def\switched{right}
    \ifx\winner\switched
      \draw[flipred,line width=1.2pt,-{Stealth[length=6pt,width=6pt]}]
        (-7,0)--(6,0);
    \else
      \draw[ink,line width=.9pt,-{Stealth[length=5pt,width=5pt]}]
        (7,0)--(-6,0);
    \fi
  \end{tikzpicture}%
}
% Separate the three comparison conditions only in the thumbnail strip.
\newcommand{\pairdivider}{\makebox[0pt][l]{%
  \begin{tikzpicture}[overlay,baseline=-2.2pt]
    \draw[black!25,line width=.4pt] (10pt,21pt)--(10pt,-64pt);
  \end{tikzpicture}}}
\begin{tabular*}{\linewidth}{@{\extracolsep{\fill}}lc*{3}{w{c}{120pt}}@{}}
\toprule
\multicolumn{2}{@{}l}{\itshape SigLIP example} &
  \bfseries Original pairs & \bfseries Swap only & \bfseries Swap and rerank\\[1pt]
\multicolumn{2}{@{}l}{Pair 1} &
  \showpair{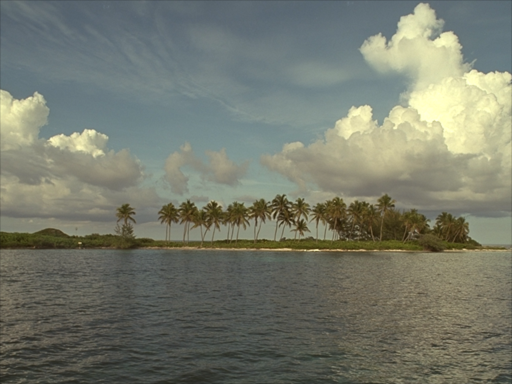}{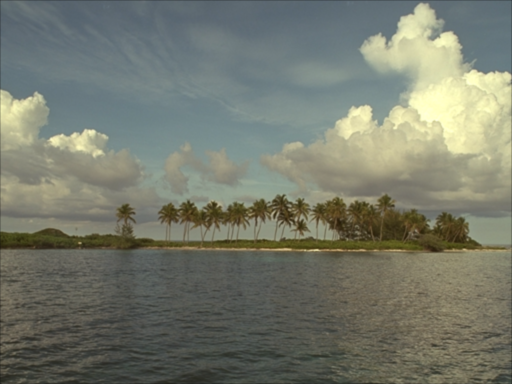}{left}\pairdivider & \showpair{16}{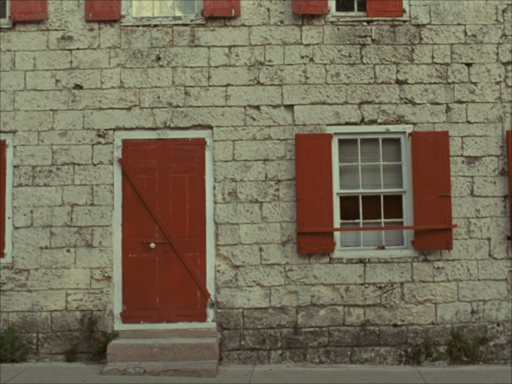}{left}\pairdivider & \showpair{16}{1}{left}\\
\multicolumn{2}{@{}l}{Pair 2} &
  \showpair{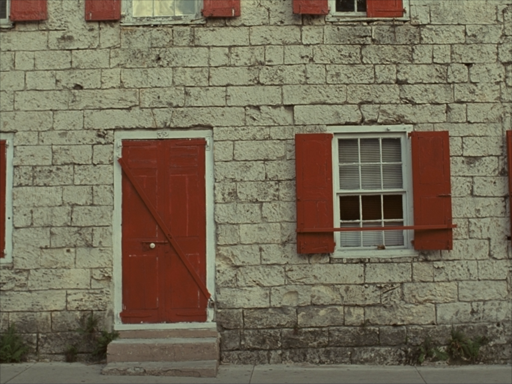}{1}{left} & \showpair{1}{16}{left} & \showpair{1}{16}{right}\\
\midrule
\multirow{2}{*}{\SCtwo} & $g=1$ & $\mathbf{0.740}$ & $0.704$ & $0.684$\\
 & $g=4$ & $\mathbf{0.746}$ & $0.742$ & $0.733$\\
\subrule
\multirow{2}{*}{\QDASC} & $g=1$ & $\mathbf{0.742}$ & $\mathbf{0.742}$ & $0.668$\\
 & $g=4$ & $\mathbf{0.744}$ & $\mathbf{0.744}$ & $0.732$\\
\bottomrule
\end{tabular*}
\end{table}

As long as each image keeps its original role, swapping leaves both prototypes and all \QDASC{} scores unchanged. For \SCtwo{}, the sum of feature distances $S$ can change, affecting the update norm but not its direction (Eq.~\eqref{eq:scale}). Reranking the new pairs can change the winners themselves, and mean SRCC falls for both methods.

\subsection{Does the effect persist across calibration sources?}
For each of four seeds, we omit one of the $25$ scenes at a time and retain the permutation cycle among the others. We also test whole images with RN50, ViT-L/14, OpenCLIP B/32 and SigLIP B/16. On $25$ KADIS scenes~\citep{lin2019kadid}, we generate five levels of $25$ distortions and omit one random type per seed to keep the pair count fixed. This tests source transfer under the whole-image protocol.

\begin{table}[ht]
\centering
\tableformat
\caption{Swapping partners across scenes before selection reduces mean SRCC more at adjacent levels than at the extremes. We compute $\Delta$Loss (adjacent minus extreme) before rounding and estimate confidence intervals by jackknifing source scenes. Means cover five databases and four runs with eight encoders for five views and four for whole images.}
\label{tab:source}
\begin{tabular*}{\linewidth}{@{\extracolsep{\fill}}lccccc@{}}
\toprule
\multirow{2}{*}{Source and views} & \multicolumn{2}{c}{Adjacent levels} & \multicolumn{2}{c}{Extreme levels} & \multirow{2}{*}{$\Delta$Loss ($95\%$ CI)}\\
\cmidrule(lr){2-3}\cmidrule(lr){4-5}
 & Same scene & Swapped & Same scene & Swapped & \\\midrule
TID2013, five views & $0.740$ & $0.686$ & $0.746$ & $0.733$ & $0.042\;[0.027,0.058]$\\
TID2013, whole & $0.719$ & $0.674$ & $0.728$ & $0.714$ & $0.031\;[0.018,0.044]$\\
KADIS, whole & $0.714$ & $0.642$ & $0.723$ & $0.695$ & $0.045\;[0.026,0.064]$\\
\bottomrule
\end{tabular*}
\end{table}

The larger loss at adjacent levels persists on KADIS with the same four whole-image encoders (Table~\ref{tab:source}). The five-view test adds four encoders, so the first two rows do not isolate the effect of adding quadrants.

\clearpage
\section{Direction and Norm of the Visual Update}
\label{app:bias}
\subsection{How much does the update norm matter?}
\label{app:normalization}
With the $600$ endpoint pairs and test features unchanged, we vary $h$ in $U(\tvec+h\,U(\mathbf D))$, where $\mathbf D=\sum_c\dvec_c$. The mean feature difference uses $h=\|\mathbf D\|/C$ and \SCtwo{} uses $h=\|\mathbf D\|/S$. For the cross-scene control, we replace each term in $S$ with the mean distance from that winner to the losers from the other $24$ scenes under the same distortion type.

\begin{table}[!ht]
\centering
\tableformat
\caption{Effect of the update norm $h$ with the direction held constant. Ranges span eight encoders. Bold marks the highest mean over eight encoders and five databases at three decimal places, including ties.}
\label{tab:norm}
\begin{tabular*}{\linewidth}{@{\extracolsep{\fill}}lccc@{}}
\toprule
Update rule & Norm $h$ & SRCC $\uparrow$ & PLCC $\uparrow$\\\midrule
None (text only) & $0$ & $0.671$ & $0.678$\\
Mean feature difference & $0.168$--$0.246$ & $0.736$ & $0.748$\\
Cross-scene distances & $0.203$--$0.313$ & $0.741$ & $0.754$\\
\multirow{2}{*}{Fixed update norm} & $1.000$ & $0.734$ & $0.753$\\
 & $0.500$ & $\mathbf{0.746}$ & $\mathbf{0.762}$\\
\subrule
\SCtwo{} (within-scene distances) & $0.436$--$0.522$ & $\mathbf{0.746}$ & $\mathbf{0.762}$\\
\bottomrule
\end{tabular*}
\end{table}

Fixing the update norm at $h=0.5$ gives nearly the same mean correlations as \SCtwo{} (Table~\ref{tab:norm}). This value lies within the narrow range of norms observed across encoders. Increasing $h$ to $1$ lowers both mean correlations. The results provide little evidence that the norm needs to vary across encoders.

A fixed coefficient and a fixed norm give different updates. Table~\ref{tab:views}b sets $\lambda=0.5$ in its last column and adds $0.5\mvec$, giving $h=0.5\|\mvec\|$ between $0.218$ and $0.261$. Table~\ref{tab:norm} instead fixes $h=0.5$ by adding $0.5\,U(\mvec)$ for every encoder. Both operations preserve the update direction. Giving the normalized feature differences equal weight can change it.

\subsection{What changes at a common rotation angle?}
We fix each encoder's angle $\theta=\arccos(\tvec^\top\vvec)$ from the five-image groups. For each swap condition we use $\cos\theta\,\tvec+\sin\theta\,U(\rvec)$, since $\rvec$ is nonzero and orthogonal to $\tvec$. Swapping costs $0.078$, $0.045$, $0.022$ and $0.011$ in mean SRCC at gaps $1$ to $4$. The adjacent loss exceeds the extreme loss in all $40$ settings.

\paragraph{Endpoints and covariance.}
For all $600$ groups in Appendix~\ref{sec:pairbudget}, $U(\proj\mvec_{\mathrm{cov}})$ and $U(\rvec)$ have mean cosine $0.991$. We now impose the \SCtwo{} angle on each alternative to isolate direction. Projecting the leading eigenvector of $\mathbf W$ (oriented toward $\tvec$) onto $\tvec^\perp$ gives mean SRCC $0.739$, versus $0.745$ for $\proj\mathbf W\tvec$ and $0.746$ for \SCtwo{}.

\subsection{Do smaller opinion gaps imply larger losses?}
For each distortion type and level pair, we take the eight scenes with the smallest or largest absolute MOS gaps. We permute the more distorted partners within each subset and recalibrate on $192$ pairs. We reselect after omitting each scene, so the jackknife intervals are approximate. Source MOS enters this diagnostic but not calibration.

\begin{table}[ht]
\centering
\tableformat
\caption{SRCC loss from partner swaps by mean opinion score (MOS) gap. We compute $\Delta$Loss (small minus large gaps) before rounding and estimate confidence intervals by jackknifing scenes. Means cover eight encoders, five databases and four runs.}
\label{tab:mos}
\begin{tabular*}{\linewidth}{@{\extracolsep{\fill}}lccccc@{}}
\toprule
\multirow{2}{*}{Levels} & \multicolumn{2}{c}{Small MOS gaps} & \multicolumn{2}{c}{Large MOS gaps} & \multirow{2}{*}{$\Delta$Loss ($95\%$ CI)}\\
\cmidrule(lr){2-3}\cmidrule(lr){4-5}
 & Same scene & Swapped & Same scene & Swapped & \\\midrule
Adjacent & $0.736$ & $0.678$ & $0.739$ & $0.685$ & $0.005\;[-0.004,0.014]$\\
Extreme & $0.745$ & $0.727$ & $0.746$ & $0.735$ & $0.008\;[-0.002,0.017]$\\
\bottomrule
\end{tabular*}
\end{table}

The estimated loss is slightly larger for smaller MOS gaps at both level gaps (Table~\ref{tab:mos}). Both intervals include zero, so the difference between adjacent and extreme levels does not establish a corresponding effect of perceived quality gaps.

\clearpage
\subsection{Distinguishing quality from selection bias}
\label{app:directionbias}
\begin{figure}[!ht]
\centering
\begin{tikzpicture}[x=1pt,y=1pt,font=\footnotesize]
% Identical axes and markers for the two severity gaps. Both curves use
% projections orthogonal to the initial text direction.
\begin{scope}[inner sep=0pt]
\draw[oldscore,line width=1pt] plot[mark=*,mark size=1.8pt,mark indices={2}]
 coordinates {(27,113) (35,113) (43,113)};
\node[anchor=west] at (47,113) {Fit to human ratings};
\draw[newscore,dashed,line width=1pt] plot[mark=square*,mark size=1.8pt,
 mark options={solid,fill=white},mark indices={2}]
 coordinates {(130,113) (138,113) (146,113)};
\node[anchor=west] at (150,113) {Scene variation};
\node[rotate=90] at (4,45) {Cosine with residual $\rvec$};
\node at (131,-23) {Cross-scene pairs (\%)};
\end{scope}
\foreach \off/\g/\lab in {33/1/{(a) Adjacent levels},138/4/{(b) Extreme levels}}{
\ifnum\g=4\pgfplotsset{yticklabel=\empty}\fi
\begin{axis}[chart,scale only axis,width=89pt,height=85pt,
 at={(\off pt,2pt)},anchor=south west,
 xmin=-4,xmax=104,ymin=.25,ymax=1,xtick={0,25,50,75,100},
 ytick={.3,.5,.7,.9},ymajorgrids,
 title={\lab},title style={font=\small,at={(.5,1.005)},anchor=south,inner sep=0pt,yshift=0pt},
 yticklabel style={/pgf/number format/fixed,/pgf/number format/precision=1}]
 \addplot[oldscore,mark=*,mark size=1.85pt] table[x=share,y=cos_ref_perp\g] {fig-grid.dat};
 \addplot[newscore,dashed,mark=square*,mark size=1.8pt,mark options={solid,fill=white}]
   table[x=share,y=cos_cov_perp\g] {fig-grid.dat};
\end{axis}}
\end{tikzpicture}
\caption{Exchanging partners across scenes reduces alignment with human ratings more at adjacent levels than at the extremes. We report mean cosines between the orthogonal residual $\rvec$ and each projected reference direction over eight encoders and ten runs.}
\label{fig:bias}
\end{figure}
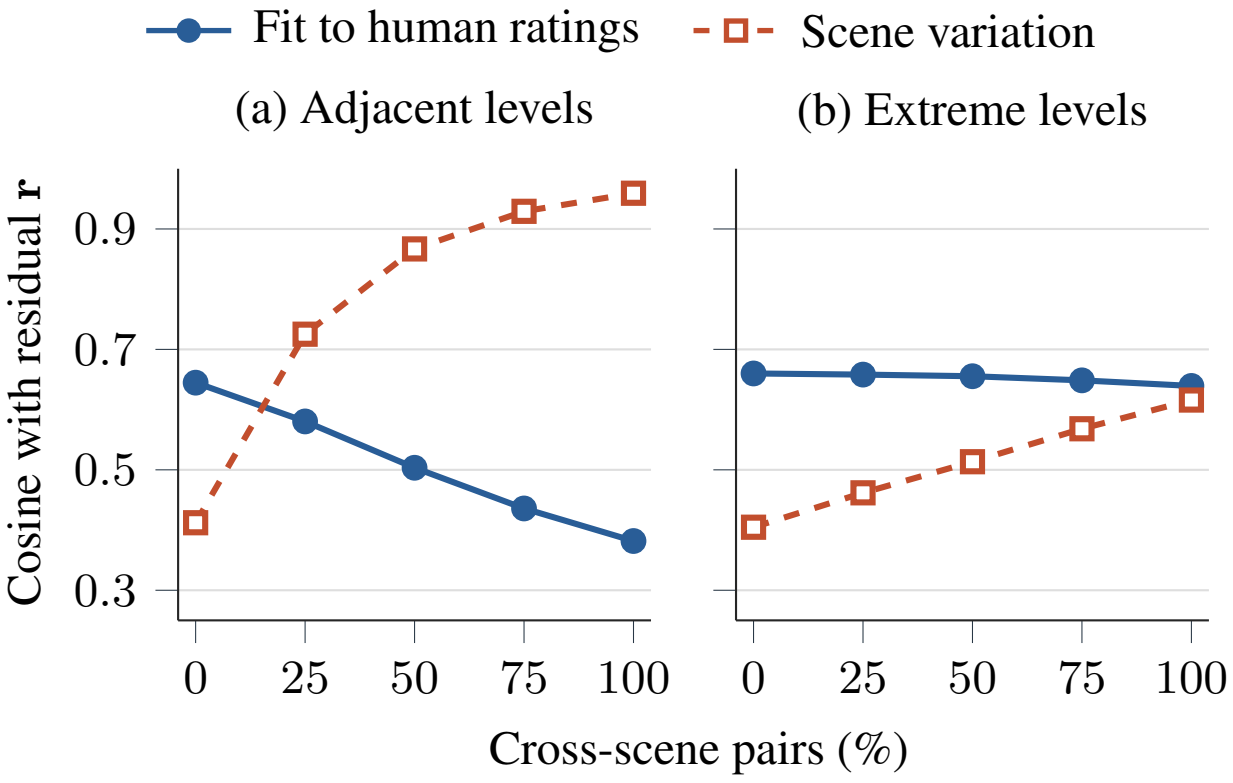

\paragraph{Two reference directions.}
Fig.~\ref{fig:bias} compares the orthogonal residual $\rvec$ with two directions that play no role in prediction. For each of the $120$ TID2013 combinations of distortion type and level, we center the features across the $25$ scenes. The covariance of these residuals gives $\scenecov$. The first reference is $U(\proj\scenecov\tvec)$, motivated by Appendix~\ref{app:aniso}. For the second, we leave out the test database and fit a ridge predictor on the other four databases. Within each database we center the features and standardize MOS. We average the four feature covariance matrices and feature--score cross-covariances with equal weights, giving $\mathbf V$ and $\mathbf g$, respectively. The supervised reference is $U\big(\proj(\mathbf V+0.01\,\operatorname{tr}(\mathbf V)\Id)^{-1}\mathbf g\big)$. It is a proxy for directions associated with human ratings, not an assumed true axis.

\paragraph{Which direction changes?}
At adjacent levels, once we swap a quarter of the partners, the orthogonal residual aligns more closely with scene variation than with the direction fitted to ratings (Fig.~\ref{fig:bias}a). At the extremes, alignment with scene variation also increases, but alignment with the rating direction changes little (Fig.~\ref{fig:bias}b). We estimate the scene covariance and the residual from the same photographs, so their alignment need not persist on new scenes.

\paragraph{Removing the designed severity difference.}
Within each distortion type and level, we randomly partition the $25$ scenes into five groups of five. These $600$ groups have no designed difference in severity, although perceived quality may vary. We average the normalized feature differences with equal weights. The mean update norm falls from $0.333$ to $0.042$ when we randomly reverse their signs. Despite its larger norm, the original update lowers mean SRCC from $0.671$ to $0.652$. This control tests for selection bias without assuming that comparisons within and across scenes are equally difficult.

\paragraph{Does the covariance direction transfer across scenes?}
Here we compare full directions, retaining the text component. With uniform weighting, the visual update and $\scenecov\tvec$ have mean cosine $0.988$ when estimated on the same photographs. To examine this dependence, we split the scenes into sets of $12$ and $13$. In each half, we now use all pairs within each distortion type and level, normalize their differences and orient them by text. The mean cosine with $\scenecov\tvec$ is $0.980$ for the same half but $0.297$ for the other half, averaged across both halves, ten partitions and eight encoders. These are pair estimates, not repeats of the five-image control. The drop cautions against treating a covariance estimated from a small set of scenes as a general correction for bias.

\clearpage
\section{Selection with Additional Information}
\label{app:systems}
\subsection{Does a reference or the distortion order help?}
Each group covers five levels of one distortion. The two text-score columns of Table~\ref{tab:selectionclip} differ only in whether images in a group share the scene. The other rules use the least and most distorted images or the versions closest to and farthest from a pristine reference in cosine similarity. Only distorted images enter Eq.~\eqref{eq:mean}.

\begin{table}[!ht]
\centering
\tableformat
\caption{\textbf{Holding the scene constant improves mean SRCC for seven encoders.} Five-database SRCC\,/\,PLCC ($\uparrow$) before calibration and for the four rules in Table~\ref{tab:selection}. Bold marks row maxima per metric before rounding.}
\label{tab:selectionclip}
\small
\begin{tabular*}{\linewidth}{@{\extracolsep{\fill}}lccccc@{}}
\toprule
\multirow{2}{*}{Encoder} & \multirow{2}{*}{Initial} & Five scenes & \multicolumn{3}{c}{One scene}\\
\cmidrule(lr){3-3}\cmidrule(lr){4-6}
 & & Text score & Text score (\SCtwo) & Known severity & Reference similarity\\
\midrule
\tableinput tab-choice_all.tex
\bottomrule
\end{tabular*}
\end{table}

On ViT-L/14, holding the scene constant lowers KonIQ-10k SRCC from $0.768$ to $0.749$, offsetting small gains on the other four databases. Its five-database mean falls by $0.001$.

\paragraph{When distortion types differ.}
Mixing five types per scene ($20$ draws) favors text over references: $0.741/0.757$ vs.\ $0.729/0.745$ on RN50 and $0.788/0.801$ vs.\ $0.780/0.793$ on ViT-L/14. Both gaps narrow within types.

\clearpage
\subsection{Does grouping help with prototype scoring?}
With identical inputs, grouping by scene and distortion type beats random grouping in $34$ of $40$ settings for \SCtwo{} and improves the mean for both scoring rules (Table~\ref{tab:groups}).

\begin{table}[!ht]
\centering
\tableformat
\caption{\textbf{Grouping by scene helps both scoring rules.} We use the same prompts, views and selections for \SCtwo{} and \QDASC{}~\citep{signal}. Distinct means five different values per group. Bold marks the best mean SRCC\,/\,PLCC ($\uparrow$) over eight encoders and five databases ($20$ draws for randomized groups).}
\label{tab:groups}
\small
\begin{tabular*}{\linewidth}{@{\extracolsep{\fill}}cccc@{}}
\toprule
Scene & Distortion type & \SCtwo & \QDASC\\\midrule
\tableinput tab-policy.tex
\bottomrule
\end{tabular*}
\end{table}

\subsection{Does the selection rule matter for QDA?}
We next use QDA's own prompts and whole-image features~\citep{signal}. Each of $15$ draws includes $100$ KADIS scenes~\citep{lin2019kadid}, $25$ distortions and five levels. We rank by projection onto the difference of QDA's text prototypes or by similarity to the original.

\begin{table}[!ht]
\centering
\tableformat
\caption{QDA~\citep{signal} on KADIS with two prototype sizes (distorted images per prototype). We average the median SRCC\,/\,PLCC ($\uparrow$) over $15$ draws per database across five databases. Bold marks column maxima for each metric.}
\label{tab:prototypes}
\small
\begin{tabular*}{\linewidth}{@{\extracolsep{\fill}}llcccc@{}}
\toprule
\multirow{2}{*}{Grouping} & \multirow{2}{*}{Selection cue} & \multicolumn{2}{c}{RN50~\citep{radford2021clip}} & \multicolumn{2}{c}{ViT-L/14~\citep{radford2021clip}}\\
\cmidrule(lr){3-4}\cmidrule(lr){5-6}
& & $2{,}500$ & $5{,}000$ & $2{,}500$ & $5{,}000$\\\midrule
\tableinput tab-prototype_selection.tex
\bottomrule
\end{tabular*}
\end{table}

\paragraph{Grouping and access to references.}
We select extremes from the full pool, per scene ($25$ or $50$ per prototype), or per scene and distortion ($1$ or $2$). With text scores, equal representation per scene beats pooling even with half as many examples (Table~\ref{tab:prototypes}). Using references helps RN50 but hurts ViT-L/14 under both grouping rules.

\clearpage
\section{Generalization Beyond Image Quality}
\label{app:other}
Rank each group of $n$ images by $T$. With $k=\max(1,\lfloor n/5\rfloor)$, $\dvec_c$ is the top-$k$ mean feature minus the bottom-$k$ mean. The bound in Section~\ref{sec:margin} holds with each range replaced by the corresponding gap in mean scores.

\begin{table}[ht]
\centering
\tableformat
\caption{Mean mAP (scene attributes) or pair accuracy over eight encoders at fixed inputs. The control gives each group difference an independent random sign. Bold marks the highest mean. \emph{Improved} counts encoders that score higher after calibration.}
\label{tab:other}
\small
\begin{tabular*}{\linewidth}{@{\extracolsep{\fill}}llcccc@{}}
\toprule
Task & Dataset & Initial & Random signs & Calibrated & Improved\\\midrule
\tableinput tab-transfer.tex
\bottomrule
\end{tabular*}
\end{table}

\paragraph{Scene attributes.}
We use four prompt pairs per Transient attribute~\citep{laffont2014}, e.g., \emph{a photo of a scene in winter.} / \emph{a photo of a scene outside of winter.} We calibrate on $6{,}904$ frames from $81$ cameras and test on $1{,}667$ from $20$ others. For SUN~\citep{sunattr}, we rerank the calibration frames with one pair per attribute, e.g., \emph{a scene with trees} / \emph{a scene without trees}, and test $102$ attributes on $14{,}340$ images. We average AP over attributes with both positives and negatives (ratings $>0.800$ and $<0.200$ with at least five votes on Transient, $\geq 0.500$ and $0$ on SUN).

\paragraph{Variation within cameras.}
For this diagnostic alone, we take the square root of the mean within-camera variance of human ratings (at least five votes per frame). Across $14$ shared attributes, its Spearman correlation with AP gain averaged over encoders is $0.947$ on SUN and $0.147$ on unseen cameras ($0.044$ for all $40$ Transient attributes).

\paragraph{Relative shoe attributes.}
Each attribute uses one pair, e.g., \emph{a photo of pointy shoes} / \emph{a photo of round-toed shoes}. Groups contain at least five shoes of one type. For WhittleSearch~\citep{whittle}, we calibrate on $50{,}022$ UT-Zappos50K images~\citep{zappos,semjitter} ($20$ types) and test $1{,}140$ ordered pairs over ten attributes. For UT-Zappos50K, we calibrate on ten WhittleSearch types and test ten splits of $300$ pairs across four attributes. Ties earn half credit.

\begin{figure}[!ht]
\centering
\begin{tikzpicture}[x=1pt,y=1pt,inner sep=0pt,font=\small]
  \node[anchor=east,font=\small\bfseries] at (68,0) {Object count};
  \node[anchor=east] at (68,-26) {Fixed object size};
  \node[anchor=east] at (68,-66) {Fixed total area};
  \foreach \seed/\offset in {2053/95,2006/307}{
    \foreach \n [count=\j from 0] in {4,9,16,25,36}{
      \node at ({\offset+40*\j},0) {$\n$};
      \foreach \mode/\y in {size/-26,area/-66}{
        \node at ({\offset+40*\j},\y)
          {\includegraphics[width=37pt]{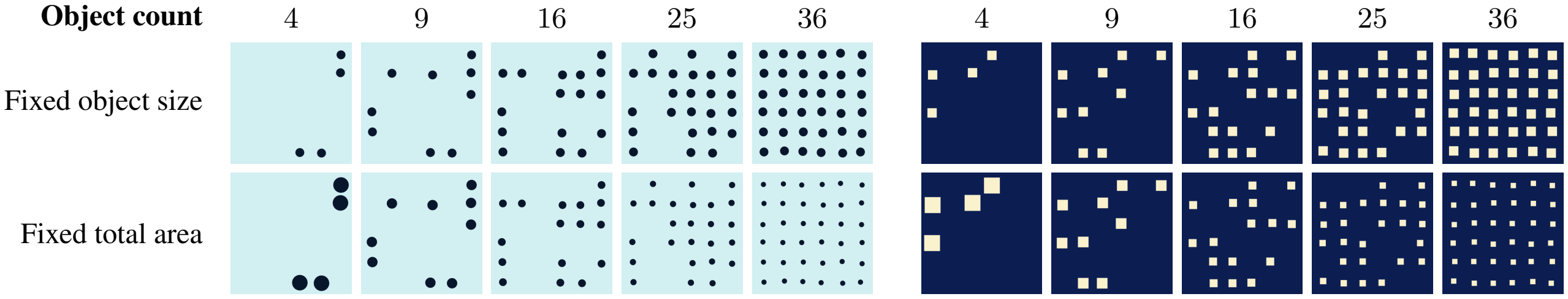}};
      }
    }
  }
\end{tikzpicture}
\caption{\textbf{Two test layouts for controlled counting.} The two rows share object positions. From $4$ to $36$ objects, total area grows ninefold in the top row. In the bottom row, the diameter or side length falls to one third, keeping the total area fixed.}
\label{fig:count-examples}
\end{figure}

\paragraph{Counting.}
We use $16$ prompt pairs, e.g., \emph{an image with many objects} / \emph{an image with few objects}. We calibrate on $32$ layouts ($448\times448$ pixels, half per condition) and test all ten pairs in each of $64$ new layouts per condition (Fig.~\ref{fig:count-examples}). We compare unequal counts among $513$ CountBench~\citep{countbench} and $459$ CARPK test images~\citep{carpk}.

\paragraph{FSC147.}
After excluding one test duplicate and classes with fewer than five photos, we group $3{,}632$ training images by class ($75$ groups)~\citep{fsc147}. Of $699{,}185$ unequal-count pairs among $1{,}190$ test images, $643{,}802$ span classes. Shape calibration gives $0.644$ pooled accuracy and $0.671$ mean accuracy across $29$ unseen classes. Photo calibration changes mean within-class accuracy by $-0.003$ ($95\%$ interval $[-0.011,0.006]$ from $10{,}000$ paired bootstrap samples of classes).

% Each column uses the same positions in both rows. PNGs are native 448-pixel
% test images from build_count_examples.py, without overlays or recoloring.

\end{document}